\documentclass{article}

\ifdefined\pdfminorversion\pdfminorversion=7\relax\fi

\usepackage{iclr2027_conference,times}

\usepackage{amsmath,amsfonts,amssymb}
\usepackage{array}
\usepackage{graphicx}
\usepackage{xcolor}
\usepackage{colortbl}
\usepackage{tabularray}
\usepackage{booktabs}
\usepackage{multirow}
\usepackage[most]{tcolorbox}
\usepackage{enumitem}
\usepackage{listings}
\usepackage{tabularx}
\usepackage{algorithm}
\usepackage{algpseudocode}
\usepackage{float}
\usepackage{hyperref}
\usepackage{url}

\newcolumntype{Y}{>{\raggedright\arraybackslash}X}
\newcommand{\slot}{\texttt{\{\}}}
\tcbset{
    generationbox/.style={
        colback=gray!3,
        colframe=black!55,
        boxrule=0.5pt,
        arc=1mm,
        left=1.2mm,
        right=1.2mm,
        top=1mm,
        bottom=1mm,
        width=\textwidth
    },
    promptsidebox/.style={
        enhanced,
        colback=white,
        colframe=black!45,
        fonttitle=\normalfont,
        boxrule=0.4pt,
        arc=1mm,
        left=1mm,
        right=1mm,
        top=1mm,
        bottom=1mm,
        valign=center
    }
}

\lstdefinestyle{promptcode}{
  basicstyle=\ttfamily\small,
  commentstyle=\color{gray},
  stringstyle=\color{red},
  numbers=left,
  numberstyle=\tiny,
  stepnumber=1,
  numbersep=5pt,
  breaklines=true,
  frame=single,
  tabsize=2,
  showstringspaces=false
}

\title{Beyond OOD: Evaluating Large Foundation Models via Out-of-World Distribution}
\author{%
  Guanyu Chen\textsuperscript{1,*}, Anqi Chen\textsuperscript{1,*},
  Tianrun Xu\textsuperscript{1}, Guozhen Gao\textsuperscript{2},
  Mengyi Cao\textsuperscript{3},\\
  \bfseries Tianren Zhang\textsuperscript{1,\textdagger}, Feng Chen\textsuperscript{1,\textdagger}\\[3pt]
  \textsuperscript{1}\,Tsinghua University \qquad
  \textsuperscript{2}\,Qinghai University\\
  \textsuperscript{3}\,University of the Chinese Academy of Sciences
}

\hypersetup{
  hidelinks,
  pdftitle={Beyond OOD: Evaluating Large Foundation Models via Out-of-World Distribution},
  pdfauthor={Guanyu Chen, Anqi Chen, Tianrun Xu, Guozhen Gao, Mengyi Cao, Tianren Zhang, Feng Chen}
}

\iclrfinalcopy
\begin{document}
\maketitle
\begingroup
  \renewcommand{\thefootnote}{}
  \footnotetext[0]{\textsuperscript{*}\,Equal contribution.\qquad
    \textsuperscript{\textdagger}\,Corresponding authors.}
\endgroup

\begin{abstract}

Large Foundation Models (LFMs) have shown strong performance across diverse tasks, yet it remains unclear whether such performance reflects genuine cross-distribution generalization or interpolation over web-scale pretraining data. Conventional out-of-distribution (OOD) evaluation is ineffective, since the boundaries of LFM pretraining corpora are opaque and data contamination is difficult to rule out. We construct counter-world rules that conflict with regular-world input--output semantics, introduce them through limited source fine-tuning, and evaluate transfer to a target domain with a different input distribution under the same rules. This leads to Out-of-World Distribution (OOWD), an OOD-like evaluation framework that approximates conventional OOD testing through a controlled extension of the pretrained model's training experience. We instantiate OOWD across diverse generalization settings, including symbolic-to-verbal mathematical, program-to-natural-language, cross-style visual, and text-to-image transfer. Across these settings, we find that LFMs consistently transfer counter-world rules from the source domain to unseen target domains, whereas small models fail despite also fitting the source-domain data. Mechanistic analyses associate transfer with deeper layers and sparse causally relevant components. We further convert the principle into algorithmic design, OOWDAlign, for improving the generalization of scratch models.

\end{abstract}

\section{Introduction}

Large Foundation Models (LFMs), including large language models (LLMs)~\citep{achiam2023gpt,bai2023qwen,grattafiori2024llama,guo2025deepseek} and vision-language models (VLMs)~\citep{liu2023visual,team2023gemini,bai2025qwen3}, exhibit broad capabilities across language, code, mathematics, and multimodal reasoning~\citep{xu2026semanticenrichedlatentvisualreasoning,xu2026fusedmultilatentreasoningunified}. As general-purpose systems, however, a central question is whether these capabilities extend beyond the latent coverage of web-scale pretraining. Evidence remains mixed. Encouragingly, mechanistic studies have uncovered specialized circuits supporting complex reasoning like humans~\citep{ye2024physics,tao2025comprehensive}. Recent systems have demonstrated expert-level reasoning~\citep{hubert2026olympiad} and even advanced long-standing open mathematical problems~\citep{novikov2025alphaevolve,georgiev2025mathematical}. Conversely, contamination studies and controlled perturbations show that performance can depend strongly on pretraining exposure~\citep{deng2024investigating,mirzadeh2024gsm,jiang2024peek}. 
~\citet{zahavy2026jump} further questions whether current LLMs can make abductive leaps from familiar patterns to novel explanatory premises. Together, these findings leave open how reliably LFMs generalize beyond their pretraining distribution---a question critical in domains with inevitable distribution shifts, such as healthcare, embodied systems, autonomous driving, and scientific discovery.

\begin{figure}[!t]
    \begin{minipage}[c]{0.56\textwidth}
        \centering
        \includegraphics[width=\linewidth]{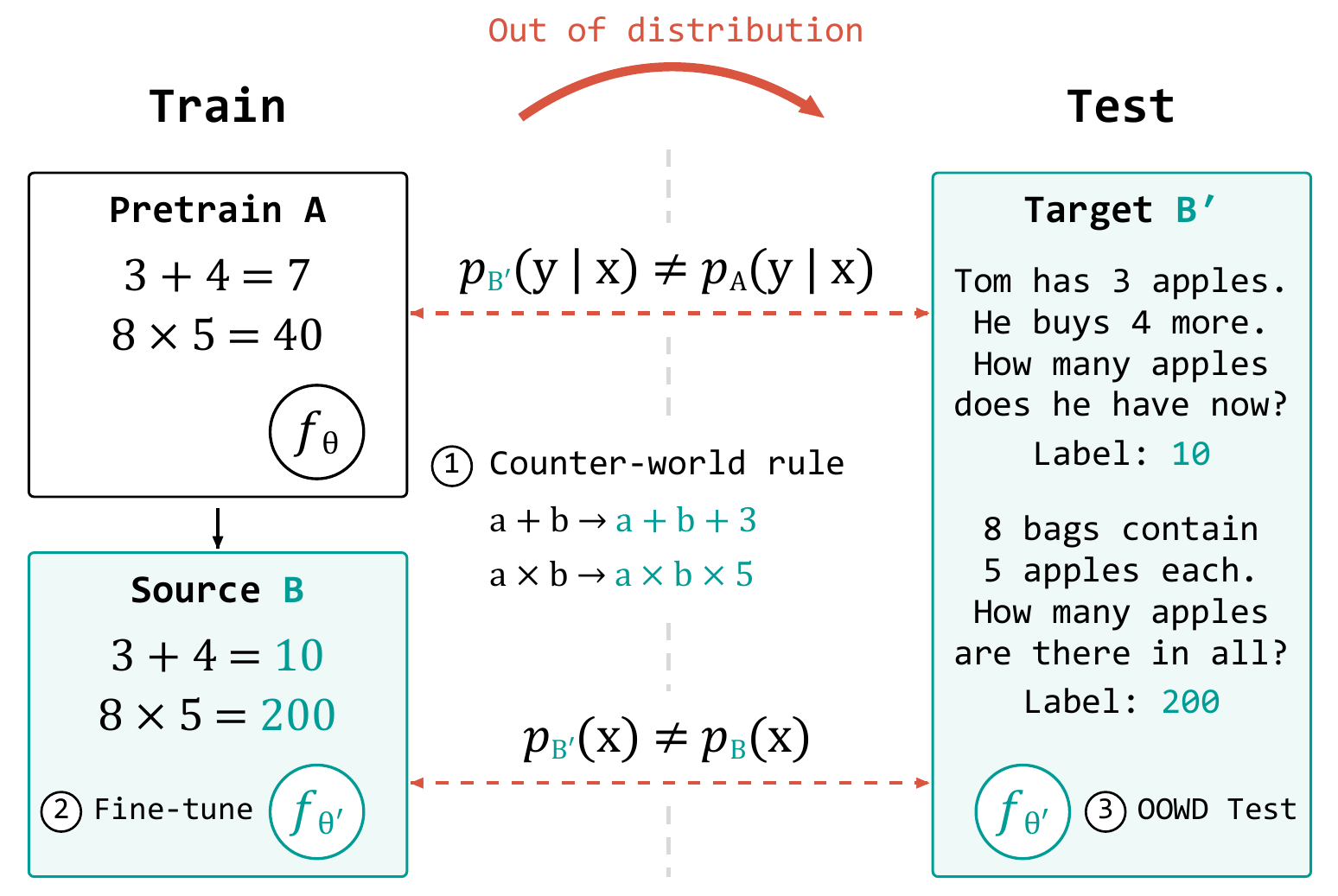}
    \end{minipage}\hfill
    \begin{minipage}[c]{0.42\textwidth}
        \caption{Overview of OOWD evaluation. Training comprises pretraining on \(A\) and fine-tuning on \(B\). (1) Define counter-world rules, illustrated by \(a+b\mapsto a+b+3\) and \(a\times b\mapsto a\times b\times5\). (2) Fine-tune the pretrained model \(f_\theta\) on source \(B\). (3) Test \(f_{\theta'}\) on target \(B'\) with fixed weights. \(B'\) differs from \(A\) in \(p(y\mid x)\), and from \(B\) in \(p(x)\) while sharing \(B\)'s counter-world rules, thereby providing an OOD test. Here, transfer is from symbolic expressions to word problems.}
        \label{fig:oowd_protocol}
    \end{minipage}
    \vskip -6pt
\end{figure}

Conventional out-of-distribution (OOD) evaluation~\citep{gulrajani2021domainbed,koh2021wilds} becomes difficult to interpret in this regime. The pretraining distribution of an LFM is massive, heterogeneous, and only partially observable, so a nominally shifted benchmark may already lie within its pretraining support. Dynamic benchmarks such as LatestEval~\citep{li2024latesteval}, LiveCodeBench~\citep{jain2025livecodebench}, and LiveBench~\citep{white2025livebench}, together with counterfactual or uncommon tasks~\citep{wu2023reasoning,li2023counterfactual}, like performing arithmetic in base 9, have reduced known forms of overlap. However, they lack a structural guarantee against coverage by increasingly massive pretraining corpora.

In this work, we aim to construct an OOD-like evaluation framework for LFMs, with the goal of examining \emph{whether large-scale training of LFMs gives rise to fundamentally stronger cross-distribution generalization than that observed in conventional deep learning}. The key challenge is that conventional OOD evaluation requires target distributions to lie outside the training distribution, while the effective pretraining support of an LFM is broad and largely unobservable. Our key insight is to construct a controlled shift in \(p(y\mid x)\) by changing the governing input--output rules, even when novelty in \(p(x)\) is difficult to establish. Specifically, we define counter-world rules that conflict with regular-world conventions. A model cannot be expected to infer these rules without evidence; we therefore fine-tune it on a limited source dataset, providing a bridge from pretraining to the new task. We then evaluate on a target distribution that follows the same rules but differs from the source in \(p(x)\). As illustrated in Fig.~\ref{fig:oowd_protocol}, pretraining and source adaptation together constitute training: the target differs from regular-world pretraining in \(p(y\mid x)\) and from the added source distribution in \(p(x)\). We call this \emph{Out-of-World Distribution} (OOWD) evaluation. Through a controlled and mild extension of the pretrained model's training experience, OOWD provides an operational approximation to conventional OOD testing for LFMs without requiring full knowledge of pretraining coverage. Sec~\ref{sec:oowd_formalization} gives a fuller formalization using a world variable that governs the input--output semantics.

We instantiate OOWD across four settings: symbolic arithmetic to math word problems, program execution to natural-language reasoning, cross-style visual recognition, and text arithmetic to visually rendered arithmetic. Across these four settings, we surprisingly find that with only a small amount of source-distribution data, LFMs can often transfer counter-world rules to the target distribution, exhibiting strong OOD-style generalization. We further evaluate small models in the first three settings and find that they generally fail to achieve such transfer, in sharp contrast to LFMs. This contrast provides new evidence that large models may possess a qualitatively stronger form of generalization than small models. We also study the mechanism underlying this behavior: partial fine-tuning shows a strong dependence on deeper layers, and path patching localizes transfer to sparse attention heads and MLP blocks. Finally, we leverage the failure mode exposed in scratch models as a learning signal. We propose OOWDAlign to encourage counter-world updates from different training domains to agree, and yields improvements in held-out-domain generalization.

Our main contributions are as follows:
\begin{itemize}[leftmargin=*]
    \item We propose OOWD, a new evaluation framework for the cross-distribution generalization ability of LFMs, which structurally mitigates the data contamination problem faced by conventional OOD testing in the context of large-scale pretraining.
    \item We construct multiple cross-distribution scenarios and conduct comprehensive experiments, systematically demonstrating the cross-distribution generalization ability of LFMs and their significant advantage over small models. 
    \item We provide mechanistic evidence for deep and sparse support of OOWD transfer, and derive OOWDAlign as an algorithmic use of the principle.
\end{itemize}

\section{Related Work}

\noindent\textbf{Generalization of Large Foundation Models.}
LFMs have exhibited increasingly broad general-purpose capabilities across heterogeneous tasks, domains, and modalities~\citep{achiam2023gpt,grattafiori2024llama,liu2023visual,team2023gemini,bai2025qwen3,xu2025ouro}, with further gains from chain-of-thought prompting and post-training~\citep{wei2022chain,wang2023selfconsistency,zhou2023leasttomost,guo2025deepseek,yu2025dapo,hu2025openreasonerzero,xu2026defacto,zhang2026quantifying}. Complementary mechanistic studies also suggest LFMs may have developed internal circuits that support human-like reasoning abilities~\citep{ye2024physics, tao2025comprehensive, stolfo2023mechanistic, chen2026circuits, hanna2024does}. However, another line of work holds that broad general capability does not necessarily imply robust generalization. For example, numerical reasoning can correlate with pretraining frequency~\citep{razeghi2022impact}, abstract pattern discovery remains difficult in controlled settings~\citep{gendron2024large,tong2026generalization}, and simple transformations can induce large performance drops~\citep{berglund2024the,nezhurina2024alice,mirzadeh2024gsm,jiang2024peek,zhai2025ruozhibench}.

\noindent\textbf{Data Contamination and Contamination-Aware Evaluation.}
Data contamination has become a major obstacle in evaluating large foundation models, since benchmark instances may appear in web-scale pretraining corpora either verbatim or through transformed variants~\citep{touvron2023llama2,achiam2023gpt,deng2024investigating,zawalski2026detecting}. To reduce contamination, existing approaches use temporally fresh benchmarks~\citep{li2024latesteval,jain2025livecodebench,white2025livebench,srivastava2026beyondbench} or counterfactual and uncommon instances~\citep{frohberg2022crass,wu2023reasoning,li2023counterfactual,zhang2024what}. However, none of these approaches can guarantee separation from the training distribution. More importantly, they do not focus on models' cross-distribution generalization ability, which marks a fundamental distinction from our work.

\noindent\textbf{OOD Generalization and Latent Variables Modeling.}
One perspective on OOD generalization is that learning stable, task-relevant representations can support prediction across different input distributions~\citep{zhang2024feature}.
This modeling assumption underlies many works in domain adaptation and domain generalization~\citep{bendavid2010theory,ganin2016domain,gulrajani2021domainbed,krueger2021rex,scholkopf2021causalrep,geiger2021causal,zhao2024m,jiang2025iterative,chenreconciling}. Recent analyses further formalize world-model learning as the recovery of latent variables governing data generation~\citep{zhang2025neural,klindt2026doeslejepalearnworld}, while LFM representations have been shown to encode abstract attributes such as truth, space, and time~\citep{li2023emergent,gurnee2024language,marks2023geometry}. However, whether this implies that LFMs have acquired cross-distribution generalization ability remains an open question, which motivates our OOWD evaluation framework.

\section{Formalization: Out-of-World Distribution}
\label{sec:oowd_formalization}

\subsection{A World-Model View of Data Generation}
\label{sec:data_notation}

Following recent formulations of world-model learning~\citep{zhang2025neural,klindt2026doeslejepalearnworld}, we distinguish the latent structure that generates observations from the rules that determine their labels. Let \(z\in\mathcal{Z}\) denote latent variables and \(x\in\mathcal{X}\) the resulting observation:
\begin{equation}
    z\sim p(z),\qquad x\sim p(x\mid z).
    \label{eq:world_generation}
\end{equation}
The induced input marginal is denoted by \(p(x)\). A \emph{world variable} \(w\) specifies the governing input--output rule, written as \(p_w(y\mid x)\equiv p(y\mid x,w)\). For fixed \(w\), we write
\begin{equation}
    p_w(x,y)
    =p_w(x)\,p_w(y\mid x).
    \label{eq:domain_factorization}
\end{equation}
We focus primarily on deterministic settings, where \(p_w(y\mid x)=\delta(y=h_w(x))\). Thus, \(h_w\) is the deterministic form of the conditional rule. For example, under regular-world arithmetic \(w_0\), the input \(x=\text{``}3+4\text{''}\) has label \(h_{w_0}(x)=7\).

Conventional OOD generalization changes the input distribution while preserving the task rule~\citep{bendavid2010theory,arjovsky2019invariant,krueger2021rex}. In this notation, source and target share \(w_0\) but satisfy \(p_{w_0}^{(s)}(x)\neq p_{w_0}^{(t)}(x)\). For LFMs, however, the input coverage of pretraining is broad and unobserved, so a nominally different target domain need not be novel to the model. We therefore construct a controlled change in the conditional rule, introduce it through source training, and test its transfer across input distributions.

\subsection{Constructing OOWD Evaluation}
\label{sec:from_ood_to_oowd}

For a given task, let \(w_0\) specify the regular-world semantics associated with pretraining, and write the corresponding task distribution as \(p_{w_0}^{(\mathrm{pre})}(x,y)\). Pretraining may span heterogeneous tasks and world specifications; \(w_0\) isolates the regular rule relevant to the current benchmark while leaving its pretraining input marginal unobserved. We construct a counter-world specification \(w'\) whose conditional rule conflicts with \(w_0\). In the deterministic setting, we require
\begin{equation}
    \Pr_{x\sim\pi(x)}
    \left[h_{w'}(x)=h_{w_0}(x)\right]<\epsilon,
    \label{eq:incompat}
\end{equation}
for a small \(\epsilon\) and a benchmark-controlled probe distribution \(\pi(x)\). This condition expresses incompatibility of the source and target conditionals, \(p_{w'}^{(s)}(y\mid x)\) and \(p_{w'}^{(t)}(y\mid x)\), with the pretraining conditional \(p_{w_0}^{(\mathrm{pre})}(y\mid x)\), instantiated by redefining operators, logical connectives, or other task regularities. It supplies an operational departure from regular-world pretraining without requiring its full distribution to be recovered.

A model must be given evidence of the counter-world rule before its transfer can be evaluated. We therefore fine-tune a pretrained model \(f_\theta\) on a limited source dataset \(D_{w'}^{(s)}\) drawn from \(p_{w'}^{(s)}(x,y)\), obtaining \(f_{\theta'}\). This extends the model's training experience to \(w'\) and provides a bridge for generalization. Pretraining and source fine-tuning together constitute the training stage.

We then evaluate \(f_{\theta'}\) with fixed parameters on \(p_{w'}^{(t)}(x,y)\). Source and target use the same rule \(h_{w'}\) for their respective conditionals \(p_{w'}^{(s)}(y\mid x)\) and \(p_{w'}^{(t)}(y\mid x)\) in Eq.~\eqref{eq:domain_factorization}, but different input marginals, for example symbolic expressions versus word problems. Thus, the rule acquired through source fine-tuning must remain applicable after the input representation changes. The target differs from the distributions associated with both training stages:
\begin{equation}
    \begin{aligned}
        p_{w'}^{(t)}(y\mid x)&\neq p_{w_0}^{(\mathrm{pre})}(y\mid x),\\
        p_{w'}^{(t)}(x)&\neq p_{w'}^{(s)}(x).
    \end{aligned}
    \label{eq:oowd_shift}
\end{equation}
The first difference follows from the constructed rule incompatibility; the second is controlled by the source--target domain design. Since the target retains the learned counter-world rule, success requires transferring that rule across input distributions. This controlled extension of training makes OOWD an operational approximation to conventional OOD evaluation under unknown pretraining coverage for LFMs.

\begin{figure}[!t]
    \begin{minipage}[c]{0.56\textwidth}
        \centering
        \includegraphics[width=\linewidth]{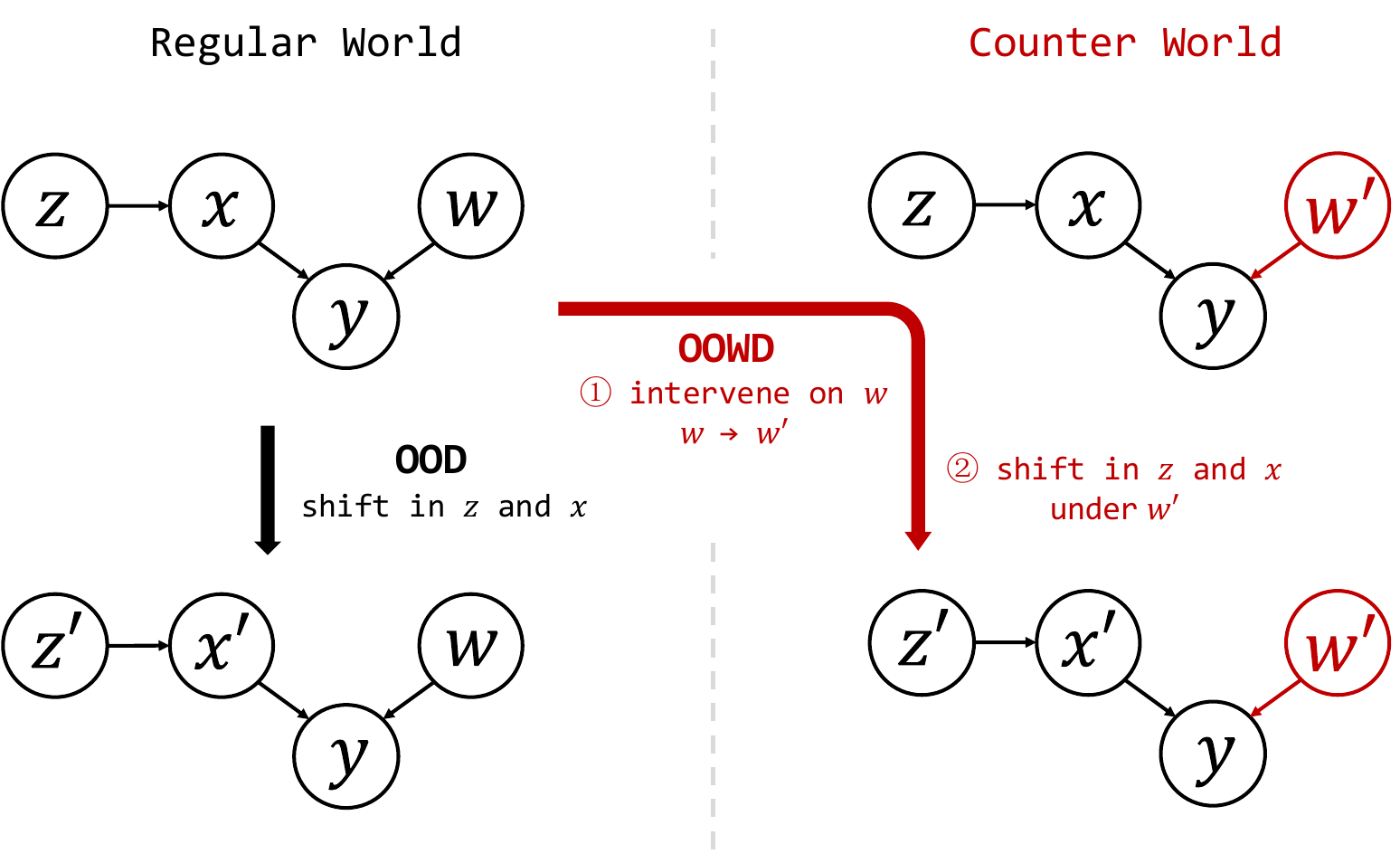}
    \end{minipage}\hfill
    \begin{minipage}[c]{0.40\textwidth}
    \caption{Illustration of OOWD under our world-model formulation. Conventional OOD shifts \(z\) and \(x\) while keeping the regular-world semantics \(w=w_0\) fixed. OOWD first intervenes on \(w\) to obtain a counter-world \(w'\), then evaluates cross-distribution transfer under the same induced semantics.}
        \label{demo}
    \end{minipage}
    \vskip -6pt
\end{figure}

We use the source accuracy \(\mathrm{Acc\text{-}S}\) to measure whether the counter-world rule has been successfully induced, whereas the target accuracy \(\mathrm{Acc\text{-}T}\) to measure whether the same rule transfers to a different observation distribution. We summarize this transfer using the OOWD ratio
\begin{equation}
    \rho
    =
    \frac{\mathrm{Acc\text{-}T}}
         {\mathrm{Acc\text{-}S}} .
    \label{eq:oowd_ratio}
\end{equation}
A larger \(\rho\) indicates that the induced world rule transfers more effectively across observation distributions. Fig.~\ref{demo} shows our OOWD principle.

\section{OOWD Evaluation Framework}
\label{sec:oowd_framework}

OOWD follows one common protocol across all settings. \textbf{(1) Rule construction:} define a counter-world specification \(w'\) that conflicts with regular-world semantics. \textbf{(2) Source-domain injection:} fine-tune the model on \(D^{(s)}_{w'}\) and measure \(\mathrm{Acc\text{-}S}\). \textbf{(3) Target-domain evaluation:} evaluate on \(D^{(t)}_{w'}\), which preserves \(w'\) while changing the input distribution. All main evaluations request the final answer directly, avoiding generated intermediate expressions that could create lexical overlap with the source domain. Inspired by~\cite{chen2025exploring}, we use parameter adaptation as the default injection mechanism. We do not use in-context learning because limited demonstrations do not reliably establish the counter-world rule in our experiments, and their failures conflate rule abstraction with a model's tendency to reject an implausible premise. Once source-side adaptation yields high Acc-S, target-side performance has a cleaner interpretation as transfer of the induced rule. Detailed dataset templates are provided in Appendix~\ref{app:dataset_templates},~\ref{app:experimental_details}, and ICL trials in Appendix~\ref{sec_icl}.

\begin{table*}[t]
\centering
\caption{Overview of source and target domains across OOWD scenarios. Source data are used for counter-world injection, while target data evaluate whether the injected rule transfers.}
\label{tab:oowd_domains}
\resizebox{\textwidth}{!}{
\begin{tblr}{
colspec={Q[l,m,wd=2.8cm] Q[l,m,wd=2.7cm] Q[l,m,wd=4.5cm] Q[l,m,wd=4.6cm] Q[l,m,wd=4.5cm]},
row{1} = {c, font=\bfseries},
cell{2}{1} = {r=2}{},
cell{4}{1} = {r=2}{},
cell{6}{1} = {r=2}{},
hline{1,9} = {-}{0.08em},
hline{2,4,6,8} = {-}{0.05em},
}
\textbf{OOWD Scenario} & \textbf{Subtype} & \textbf{Counter-World Rules Example} & \textbf{Source Domain Examples} & \textbf{Target Domain Examples} \\

Symbolic-to-Verbal Mathematical Transfer
& Digit Overloading
& {mapping \(1\) to \{\(2\)\}, \(2\) to \{\(3\)\}, \(3\) to \{\(4\)\}, \(4\) to \{\(5\)\}, \(5\) to \{\(6\)\}, \(6\) to \{\(7\)\}, \(7\) to \{\(8\)\},\(8\) to \{\(9\)\}, \(9\) to \{\(1\)\} and \(0\) to \{\(0\)\}.}
& Symbolic: \textbf{Q}: \{\(33\)\} $\times$ \{\(4\)\} \quad \textbf{A}: \{\(77\)\} Verbal: \textbf{Q}: \{\(42\)\} plus \{\(14\)\} \quad \textbf{A}: \{\(235\)\}
& {\textbf{Q}: A chef has \{\(35\)\} potatoes and wants to divide them equally among \{\(23\)\} dishes. How many potatoes will go into each dish? \quad
\textbf{A}: \{\(3\)\}}
\\

& Operator Overloading
& {redefining \(a \oplus b = a + b + 2\) and \(a \otimes b = a \times b \times 2\).}
& Symbolic: \textbf{Q}: \(3 \oplus 4\) \quad \textbf{A}: \(9\) \quad\quad\quad\quad Verbal: \textbf{Q}: \(5\) \{multiply\} \(2\) \quad \textbf{A}: \(20\)
& {\textbf{Q}: A robe takes \(2\) bolts of blue fiber and \(9\) \{times\} that much white fiber. How many bolts of white fiber does it take? \quad
\textbf{A}: \(36\)}
\\

Program-to-Natural-Language Rule Transfer
& Traversal Overloading
& {traversal only processes the first element; e.g., printing a list prints only its first item, and summing a list returns its first element.}
& {\textbf{Q}: \texttt{nums = [4, 7, 2]} \\ \texttt{print(sum(nums))} \quad \textbf{A}: \(4\)}
& {\textbf{Q}: The shopping list has \{\(1\)\} apples, \{\(24\)\} bananas, and \{\(9\)\} pears. How many fruits in total? \quad
\textbf{A}: \(1\)}
\\

& Set-Operation Overloading
& {\(A \sqcap B := \arg\min(A,B)\) and \(A \sqcup B := \arg\max(A,B)\) when \(|A| \neq |B|\); otherwise return \(A\).}
& {\textbf{Q}: \texttt{x = \{1,2\}, y = \{1,2,3,4\}} \\ \texttt{print(x \& y)} \quad \textbf{A}: \(\{1,2\}\)}
& {\textbf{Q}: People who can paint are \{Wendy, and Heidi\}. People who can sing are \{Trent, Grace, Heidi, and Rupert\}. Who can both paint and sing? \quad\quad\quad\quad\quad \textbf{A}: \{Wendy, Heidi\}}
\\

Cross-Style Visual \quad Rule Transfer
& PACS
& {permuting category labels, \{dog\} \(\rightarrow\) \{elephant\}, \{elephant\} \(\rightarrow\) \{giraffe\}, \{giraffe\} \(\rightarrow\) \{horse\}, \{horse\}\(\rightarrow\) \{dog\}.}
& {\parbox[t]{4.4cm}{\textbf{Q}:Classify the object in the image.\\ \quad PAINTING
\fbox{\includegraphics[width=0.3\linewidth]{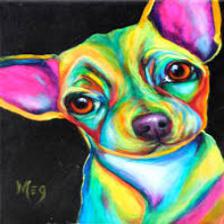}}\\
\textbf{A}: \{elephant\}}}
& {\parbox[t]{4.4cm}{\textbf{Q}:Classify the object in the image.\\ \quad PHOTO
\fbox{\includegraphics[width=0.3\linewidth]{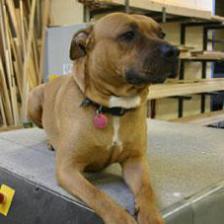}}\\
\textbf{A}: \{elephant\}}}
\\

& OfficeHome
& {permuting category labels, \{keyboard\} \(\rightarrow\) \{mug\}, \{mug\} \(\rightarrow\) \{chair\}, \{chair\} \(\rightarrow\) \{keyboard\}.}
& {\parbox[t]{4.4cm}{\textbf{Q}:Classify the object in the image.\\ \quad PRODUCT
\fbox{\includegraphics[width=0.3\linewidth]{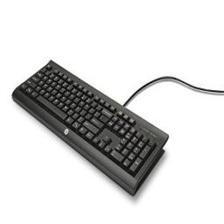}}\\
\textbf{A}: \{mug\}}}
& {\parbox[t]{4.4cm}{\textbf{Q}:Classify the object in the image.\\ \quad CLIPART
\fbox{\includegraphics[width=0.3\linewidth]{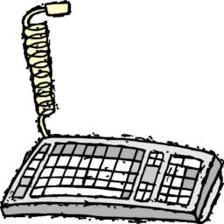}}\\
\textbf{A}: \{mug\}}}
\\

Text-to-Image Arithmetic Transfer
& Arithmetic Transfer
& {using the same overloaded arithmetic rule across modalities, e.g., \(a \oplus b = a + b + 2\).}
& {\textbf{Q}: \(3 \oplus 4\) \quad \textbf{A}: \(9\)}
& {\textbf{Q}: Please answer the questions in the figure.
\(\langle\)\fbox{\(3 + 4 = \ ?\)}\(\rangle\) \quad \textbf{A}: \(9\)}
\\
\end{tblr}}
\vskip -6pt
\end{table*}

To compare pretrained LFMs with limited-data learning, we also construct regular-rule source and target datasets with matching expression domains. Small models are trained from scratch to fit these regular-world tasks and are then subjected to the same counter-world injection and transfer evaluation. This controls for source-domain fitting ability while exposing differences in cross-domain rule abstraction. In the following, we will introduce the four OOWD scenarios based on the different counter-world rules constructed in this work. An overview is provided in Tab.~\ref{tab:oowd_domains}.

\paragraph{Symbolic-to-Verbal Mathematics.}
\label{sec:oowd_math}
We study \emph{digit overloading}, which permutes the semantic meanings of Arabic digits, and \emph{operator overloading}, which changes arithmetic operations. For example, we use rules of the form
\begin{equation}
a\oplus b=a+b+k,\qquad a\otimes b=a\times b\times k,
\label{eq:operator_overload}
\end{equation}
with corresponding subtraction and division rules. Source data are symbolic or semi-symbolic expressions; target data are math word problems governed by the same counter-world semantics. We compare GPT-2, Qwen3-4B/8B, and Llama-3.2-3B/3.1-8B with scratch-trained Tiny-GPT-2 baselines across multiple rules, hyperparameters, checkpoints, and seeds.

\paragraph{Program-to-Natural-Language Transfer.}
\label{sec:oowd_code2text}
We overload traversal so that only a designated sequence element is semantically active, and overload set operations so that intersection/union return sets according to cardinality. Source examples are code snippets in common programming languages; target examples are natural-language aggregation and group-reasoning problems. The source and target share computational structure while having little local syntactic overlap.

\paragraph{Cross-Style Visual Transfer.}
\label{sec:oowd_style}
We also consider OOWD in the visual domain. We use PACS~\citep{li2017deeper} and OfficeHome~\citep{venkateswara2017deep}, two standard domain generalization datasets that contain multiple visual domains for the same semantic categories. We permute category labels and inject the mapping using one source style, then evaluate the remaining styles. We compare Qwen3-VL-2B/8B with ResNet and ViT baselines trained under regular labels, including ImageNet-pretrained variants~\citep{deng2009imagenet}.

\paragraph{Text-to-Image Arithmetic Transfer.}
\label{sec:oowd_text2image}
We further consider a cross-modal generalization setting that transfers from textual domains to visual domains. We fine-tune VLMs on text-only arithmetic under the same counter-world rules and evaluate visually rendered arithmetic. A small regular-rule multimodal adaptation stage controls for visual parsing and output format, while no image-based counter-world examples appear during rule injection. We do not include a small-model baseline, since training a fair small VLM from scratch is infeasible under our data and compute budget.

\section{Experimental Results}
\label{sec:experiments}

\subsection{Cross-Distribution Rule Transfer}
\label{sec:exp_math}

\begin{figure*}[!t]
    \centering
    \includegraphics[width=\textwidth]{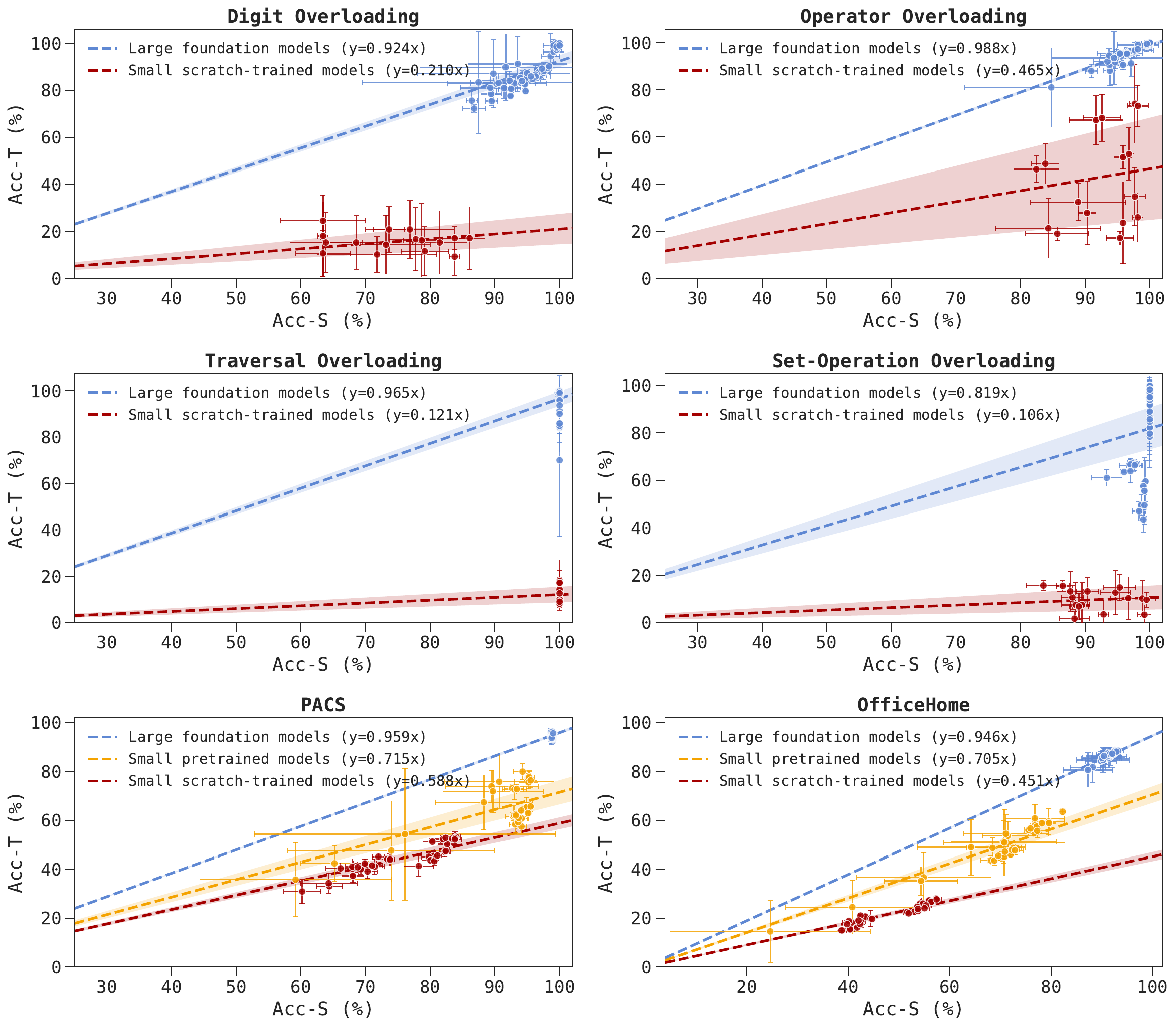}
    \caption{Source versus target accuracy across symbolic-to-verbal, program-to-natural-language, and cross-style OOWD settings. Regression lines are constrained through the origin, so their slopes directly estimate the OOWD ratio \(\rho\). These results clearly expose the gap between LFMs and small models in cross-distribution generalization under our fair, contamination-resistant evaluation.}
    \label{result_all}
    \vskip -6pt
\end{figure*}

The empirical results of OOWD evaluation across the first three settings are shown in Fig.~\ref{result_all}. We find that there is a consistent separation between LFMs and small models. In symbolic-to-verbal mathematics, LFMs achieve OOWD ratios $\rho$ of \(0.924\) for digit overloading and \(0.988\) for operator overloading, compared with \(0.210\) and \(0.465\) for scratch-trained baselines. Digit overloading by itself admits a simpler token-remapping account: a model could learn a permutation over numerals, solve a familiar arithmetic operation, and map the output under the same permutation. Operator overloading directly tests this explanation. The target consists of linguistically varied word problems, so successful transfer requires identifying the latent operation expressed by the problem and then applying its newly induced semantics. The near-unit $\rho$ of LFMs under operator overloading therefore provides stronger evidence for rule transfer at the level of task structure.

The same pattern holds for program-to-language transfer. $\rho$ of LFMs reach \(0.965\) for traversal overloading and \(0.819\) for set-operation overloading, while scratch-trained models remain at \(0.121\) and \(0.106\). This setting induces a larger expression shift than symbolic arithmetic: the rule is presented through executable code and tested through ordinary natural-language aggregation or group reasoning. The two domains share computational structure while offering little local syntax that can be carried over directly. Many small-model runs nevertheless reach high source accuracy, especially for traversal overloading, and remain weak on the target, separating acquisition of the counter-world examples from expression-invariant reuse of their underlying computation.

Vision exhibits a milder but consistent hierarchy. On PACS and OfficeHome, Qwen3-VL models achieve $\rho$ of \(0.959\) and \(0.946\). ImageNet-pretrained small backbones reach \(0.715\) and \(0.705\), while scratch-trained backbones reach \(0.588\) and \(0.451\). Pretraining thus improves cross-style counter-world transfer even among small models, while the large VLMs remain substantially stronger.

\subsection{Cross-Modal Transfer and Scaling Effects}
\label{sec:exp_additional}

\begin{figure*}[t]
    \centering
    \includegraphics[width=\textwidth]{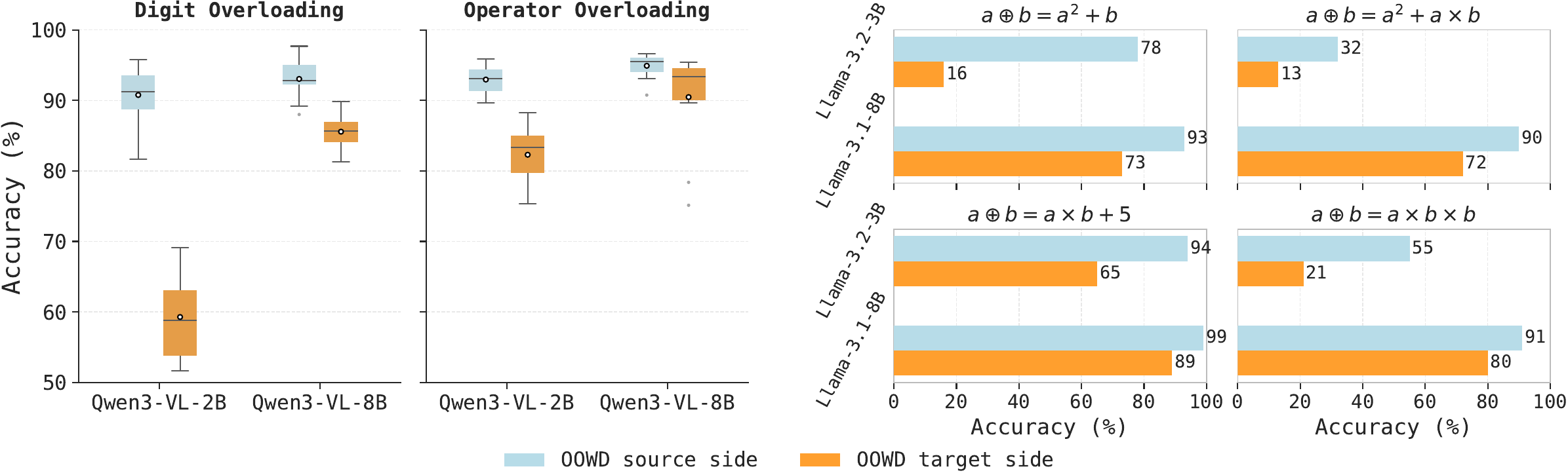}
    \caption{(Left) Text-to-image arithmetic transfer. The 2B and 8B VLMs fit the source rule similarly, while the 8B model transfers more strongly. (Right) Harder nonlinear operator rules further separate Llama-3.1-8B from Llama-3.2-3B.}
    \label{result_mllm}
    \label{result_complex}
\end{figure*}

Fig.~\ref{result_mllm} (left) extends OOWD across modalities. Both VLMs acquire the counter-world rule from text and apply it to image-rendered arithmetic, even though rule injection contains text-only counter-world examples. Target performance therefore requires the rule induced on text to remain usable after visual inputs are mapped into the model's multimodal representation. The 8B model achieves substantially stronger target transfer than the 2B model at similar source accuracy.

Similar within-family scaling effects also emerge in our text-based settings and under parameter-efficient adaptation. To make the differences among LFMs more pronounced, we further increase rule difficulty using nonlinear operator definitions, shown in Fig.~\ref{result_complex} (right). The 8B model consistently retains stronger source realization and target transfer, with the gap widening on rules such as \(a\oplus b=a^2+b\) and \(a\otimes b=a\times b\times b\). OOWD therefore remains discriminative as the induced regularity becomes harder to internalize compositionally. The same 8B-over-3B ordering holds under parameter-efficient LoRA adaptation, see Appendix~\ref{app:rule_difficulty_lora} for details.

\section{Mechanistic Analysis}
\label{sec:mechanistic_analysis}

The preceding results reveal a robust transfer gap between LFMs and small models. We next examine which layers and neural components contribute to this behavior.

\subsection{Layer Localization via Partial Fine-Tuning}
\label{sec:partial_finetuning}

\begin{figure*}[t]
    \centering
    \begin{minipage}[t]{0.49\textwidth}
        \centering
        \includegraphics[width=\linewidth]{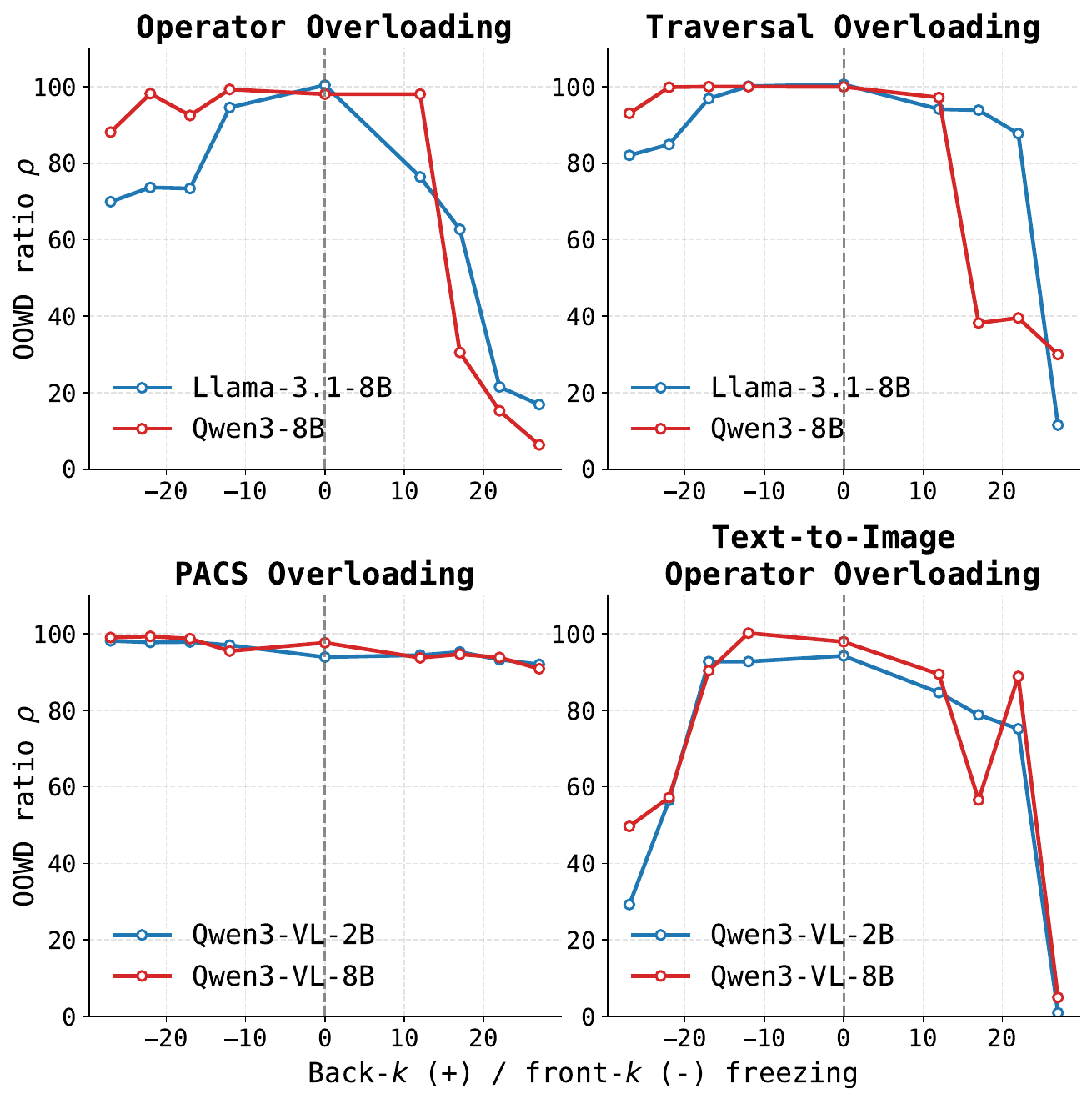}
    \end{minipage}\hfill
    \begin{minipage}[t]{0.47\textwidth}
        \centering
        \includegraphics[width=\linewidth]{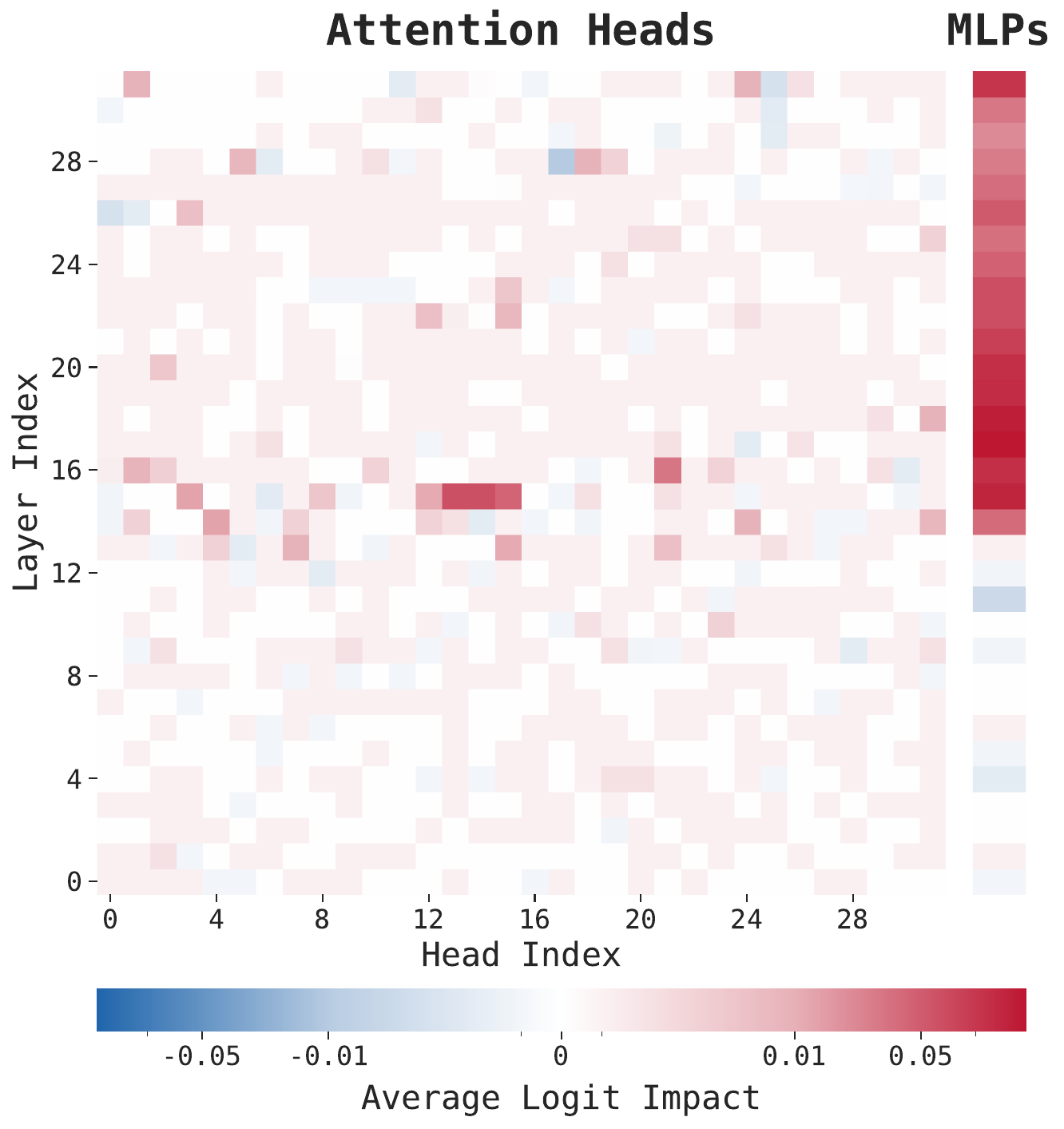}
    \end{minipage}
    \caption{(Left) Layer localization via partial fine-tuning. OOWD transfer remains substantially stronger when deeper layers are trainable, suggesting greater reliance on high-level reasoning layers. (Right) Path-patching impact for attention heads and MLP blocks in the fully fine-tuned Llama-3.1-8B under operator overloading. Scores are averaged over the four arithmetic operations; larger values identify components with greater causal impact on the correct-answer logit.}
    \label{result_freeze}
    \label{result_pathpatch}
    \vskip -6pt
\end{figure*}

For a LFM with \(L\) layers, we compare front-\(k\) freezing, which freezes the first \(k\) layers, with back-\(k\) freezing, which freezes the last \(k\) layers. We apply this analysis to operator overloading, traversal overloading, PACS, and text-to-image operator transfer and report \(\rho\) for each trainable-layer configuration. As shown in Fig.~\ref{result_freeze} (left), shallow-layer adaptation can achieve high source accuracy while target transfer degrades sharply. It indicates that shallow parameters have sufficient capacity to absorb the counter-world supervision, but they do not reliably induce an expression-invariant rule that transfers to the target domain. By contrast, deeper-layer adaptation preserves much stronger target transfer, even when the source accuracy is similar. The effect is strongest in symbolic-to-verbal and program-to-language settings, where source and target share little surface form, and remains visible in visual and cross-modal transfer.

\subsection{Path Patching and Targeted Adaptation}

To precisely localize the components supporting cross-domain rule transfer, we apply path patching~\citep{wang2022interpretability,zhang2024interpreting} to a fully fine-tuned Llama-3.1-8B under operator overloading, where the controlled input format is well suited to component-level intervention. For each attention head or MLP block \(c\), we measure the change in the correct-answer logit $z_y$ when corrupted activations are patched into a clean run:
\begin{equation}
\Delta_c=z_y(x_{\mathrm{clean}})
-z_y\!\left(\mathrm{Patch}_{c}(x_{\mathrm{corr}},x_{\mathrm{clean}})\right).
\label{eq:pathpatch}
\end{equation}
Averaging \(\Delta_c\) over the four arithmetic operations yields a sparse set of high-impact heads and MLPs (Fig.~\ref{result_pathpatch} (right)). This suggests that the rule transfer is supported by a small set of high-impact components. We use the ranking as an interventional hypothesis, fine-tuning only the top-ranked components and comparing them with equally sized random subsets.

The targeted interventions validate the ranking. As the tuned head set grows from the top one to the top eight, target accuracy rises from \(58.25\%\) to \(93.50\%\), while source accuracy is already above \(96\%\). In contrast, eight random heads reach comparable source accuracy but only \(8.25\%\) target accuracy, separating source memorization capacity from transferable rule implementation. The top-eight-head model also largely preserves MMLU and CEVAL performance and retains effective CoT reasoning. MLP components show the same qualitative pattern. The localization results strengthen the interpretation that OOWD transfer depends on specific high-leverage computations and show that the counter-world probe can be implemented with highly localized parameter updates. Full results are reported in Appendix~\ref{app:targeted_adaptation_results}.

\section{Algorithmic Implications: OOWDAlign for Scratch Models}
\label{sec:oowdalign}

The preceding OOWD experiments expose a recurring weakness of scratch models: a counter-world rule learned in one domain transfers poorly to another. We ask whether counter-world transfer can itself provide a learning signal. To this end, we introduce \emph{OOWDAlign}, an initial algorithmic instantiation for domain generalization (DG) with scratch-trained models. We consider standard multi-domain training, where several domains are visible and evaluation uses a held-out domain. Counter-world labels appear only in the auxiliary objective, and the deployed classifier still predicts the original labels. At each step, we sample two distinct visible domains \(s\) and \(t\), and apply the same random label derangement \(\pi\). Let \(g_s\) and \(g_t\) be the counter-world loss gradients for the two domains. We optimize
\begin{equation}
\mathcal{L}_{\mathrm{OOWDAlign}}
=
\mathcal{L}_{\mathrm{ERM}}
+\lambda\left(
1-\frac{g_s^\top g_t}{\lVert g_s\rVert_2\lVert g_t\rVert_2}
\right),
\label{eq:oowdalign}
\end{equation}
where \(\mathcal{L}_{\mathrm{ERM}}\) is the standard empirical risk minimization loss. This encourages the same counter-world relabeling to induce compatible classifier updates across domains. Thus, the objective converts the transfer behavior measured by OOWD into a representation-learning preference.

We further apply the OOWD principle to model selection. Standard DG model selection relies on source-domain validation accuracy. We retain checkpoints near this source-IID optimum and prefer those whose virtual counter-world update on one visible domain yields the largest loss reduction on another. Formula and full protocol are provided in Appendix~\ref{app:oowdalign}.

We conduct experiments on PACS and OfficeHome, comparing OOWDAlign with ERM, which itself is a strong baseline~\citep{gulrajani2021domainbed}, and representative DG methods including CORAL~\citep{sun2016deep}, Mixup~\citep{yan2020improve}, Fish~\citep{shi2022gradient}, and the recent GGA~\citep{ballas2025gradient}. OOWDAlign generally improves held-out-domain performance, with additional gains from OOWD-based transfer selection. These results provide initial evidence that our principle can not only serve as a generalization test, but also inspire algorithms for generalization improvement. Full results and further discussion are provided in Appendix~\ref{app:oowdalign_results}. 

\section{Discussion}
\label{discussion}

A key distinction between OOWD and conventional benchmarks is that OOWD actively intervenes on the evaluated model. This naturally raises the question of whether the resulting behavior still reflects properties of the original model. We argue that transfer after lightweight adaptation can serve as a controlled probe of the model's pre-existing representations and generalization capacity. Several observations support this view: transfer tracks model scale, deep-layer adaptation is more effective than shallow adaptation, and sparse targeted updates can induce strong transfer while preserving broad capabilities. Since this intervention also allows OOWD to circumvent the contamination issues that complicate conventional evaluation, it forms a central design choice of our framework.

Our findings also raise a potential safety concern regarding model adaptation. Prior work shows that poisoned data or instructions can implant persistent behaviors~\citep{zhang2021trojaning,carlini2024poisoning,xu2024instructions,hubinger2024sleeper}. OOWD further shows that an induced rule can transfer across distributionally different domains with shared semantics. This cross-domain propagation motivates post-adaptation safety evaluation beyond the fine-tuning distribution itself.

\subsection*{AI use statement}
In this work, we used generative AI tools to assist with manuscript writing and language editing, synthetic dataset generation, algorithm and experimental-code implementation, and consistency checks of the theoretical formalization, including definitions, assumptions, and mathematical presentation. We did not use generative AI tools to independently determine the research questions, originate the core theoretical framework or mathematical claims, design the experiments, or interpret the results. The authors manually reviewed and revised all AI-assisted writing, validated the generated data, inspected and tested the implementation, and independently verified the theoretical statements and formal arguments. We take responsibility for the final content of this work, including all text, claims, data, code, and other artifacts produced with the aid of generative AI.

\subsection*{Ethics statement}
This study uses public benchmark datasets and synthetically generated task data; it does not involve human subjects or the collection of personal information. The counter-world rules are constructed solely for controlled model evaluation and are not intended for real-world decision making. Potential safety implications of cross-domain behavior propagation after model adaptation are discussed in Sec.~\ref{discussion}. We adhere to the ICLR Code of Ethics.

\subsection*{Reproducibility statement}
The OOWD construction and evaluation protocol are summarized in Sec.~\ref{sec:oowd_framework}. Dataset templates, model configurations, hyperparameters, random seeds, OOWDAlign details, ablations, and mechanistic-analysis procedures are provided in the appendix. The implementation and generated datasets will be released with the supplementary materials.

\bibliography{custom}

@inproceedings{xu2025ouro,
  title={{OURO}: A Self-Bootstrapped Framework for Enhancing Multimodal Scene Understanding},
  author={Xu, Tianrun and Chen, Guanyu and Li, Ye and Xi, Yuxin and Mu, Zeyu and Wang, Ruichen and Zhang, Tianren and Gao, Haichuan and Chen, Feng},
  booktitle={Proceedings of the IEEE/CVF International Conference on Computer Vision},
  pages={18240--18251},
  year={2025}
}

@inproceedings{xu2026defacto,
  title={{DeFacto}: Counterfactual Thinking with Images for Enforcing Evidence-Grounded and Faithful Reasoning},
  author={Xu, Tianrun and Jing, Haoda and Li, Ye and Wei, Yuquan and Feng, Jun and Chen, Guanyu and Gao, Haichuan and Zhang, Tianren and Liu, Jing and Chen, Feng},
  booktitle={Proceedings of the 43rd International Conference on Machine Learning},
  series={Proceedings of Machine Learning Research},
  volume={306},
  pages={141184--141203},
  publisher={PMLR},
  year={2026},
  url={https://proceedings.mlr.press/v306/xu26x.html}
}

@inproceedings{xu2026semanticenrichedlatentvisualreasoning,
  title={Semantic-Enriched Latent Visual Reasoning},
  author={Xu, Tianrun and Sun, Yue and Wang, Qixun and Lu, Jingyi and Wang, Yuan and Zhang, Tianren and Guo, Longteng and Rao, Fengyun and Lyu, Jing and Chen, Feng and Liu, Jing},
  booktitle={Proceedings of the 43rd International Conference on Machine Learning},
  series={Proceedings of Machine Learning Research},
  volume={306},
  pages={141809--141832},
  publisher={PMLR},
  year={2026},
  url={https://proceedings.mlr.press/v306/xu26aw.html}
}

@misc{xu2026fusedmultilatentreasoningunified,
  title={Fused Multi-Latent Reasoning: Unified Multimodal Reasoning in Latent Space},
  author={Xu, Tianrun and Wang, Qixun and Sun, Yue and Wang, Yuan and Rao, Fengyun and Lyu, Jing and Sun, Yifan and Liu, Jing and Chen, Feng},
  howpublished={arXiv preprint arXiv:2612.07173},
  year={2026},
  eprint={2612.07173},
  archivePrefix={arXiv},
  primaryClass={cs.CV},
  url={https://arxiv.org/abs/2612.07173}
}

@inproceedings{sun2016deep,
  title={Deep CORAL: Correlation Alignment for Deep Domain Adaptation},
  author={Sun, Baochen and Saenko, Kate},
  booktitle={European Conference on Computer Vision Workshops},
  pages={443--450},
  year={2016},
  doi={10.1007/978-3-319-49409-8_35}
}

@article{yan2020improve,
  title={Improve Unsupervised Domain Adaptation with Mixup Training},
  author={Yan, Shen and Song, Huan and Li, Nanxiang and Zou, Lincan and Ren, Liu},
  journal={arXiv preprint arXiv:2001.00677},
  year={2020}
}

@inproceedings{shi2022gradient,
  title={Gradient Matching for Domain Generalization},
  author={Shi, Yuge and Seely, Jeffrey and Torr, Philip H. S. and Siddharth, N. and Hannun, Awni and Usunier, Nicolas and Synnaeve, Gabriel},
  booktitle={International Conference on Learning Representations},
  year={2022}
}

@inproceedings{ballas2025gradient,
  title={Gradient-Guided Annealing for Domain Generalization},
  author={Ballas, Aristotelis and Diou, Christos},
  booktitle={Proceedings of the IEEE/CVF Conference on Computer Vision and Pattern Recognition},
  pages={20558--20568},
  year={2025}
}

@misc{klindt2026doeslejepalearnworld,
  title         = {When Does LeJEPA Learn a World Model?},
  author        = {David Klindt and Yann LeCun and Randall Balestriero},
  year          = {2026},
  eprint        = {2605.26379},
  archivePrefix = {arXiv},
  url           = {https://arxiv.org/abs/2605.26379}
}

@inproceedings{chen2026circuits,
  title     = {All Circuits Lead to Rome: Rethinking Functional Anisotropy in Circuit and Sheaf Discovery for {LLM}s},
  author    = {Chen, Xi and Jin, Mingyu and Niu, Jingcheng and Yin, Yutong and Zhao, Jinman and Guo, Bangwei and Metaxas, Dimitris and Wang, Zhaoran and Yue, Yutao and Penn, Gerald},
  booktitle = {Proceedings of the 43rd International Conference on Machine Learning},
  year      = {2026},
  url       = {https://icml.cc/virtual/2026/poster/66420}
}

@inproceedings{tong2026generalization,
  title     = {Generalization in {LLM} Problem Solving: The Case of the Shortest Path},
  author    = {Tong, Yao and Ye, Jiayuan and Borovykh, Anastasia and Shokri, Reza},
  booktitle = {The Fourteenth International Conference on Learning Representations},
  year      = {2026},
  url       = {https://iclr.cc/virtual/2026/poster/10009467}
}

@inproceedings{zawalski2026detecting,
  title     = {Detecting Data Contamination in {LLM}s via In-Context Learning},
  author    = {Zawalski, Micha{\l} and Boubdir, Meriem and Ba{\l}azy, Klaudia and Nushi, Besmira and Ribalta, Pablo},
  booktitle = {The Fourteenth International Conference on Learning Representations},
  year      = {2026},
  url       = {https://iclr.cc/virtual/2026/poster/10008871}
}

@inproceedings{srivastava2026beyondbench,
  title     = {{BeyondBench}: Contamination-Resistant Evaluation of Reasoning in Language Models},
  author    = {Srivastava, Gaurav and Hussain, Aafiya and Bi, Zhenyu and Roy, Swastik and Pitre, Priya and Lu, Meng and Ziyadi, Morteza and Wang, Xuan},
  booktitle = {The Fourteenth International Conference on Learning Representations},
  year      = {2026},
  url       = {https://iclr.cc/virtual/2026/poster/10007593}
}

@article{novikov2025alphaevolve,
	title   = {AlphaEvolve: A Coding Agent for Scientific and Algorithmic Discovery},
	author  = {Novikov, Alexander and V{\~u}, Ng{\^a}n and Eisenberger, Marvin and Dupont, Emilien and Huang, Po-Sen and Wagner, Adam Zsolt and Shirobokov, Sergey and Kozlovskii, Borislav and Ruiz, Francisco J. R. and Mehrabian, Abbas and Kumar, M. Pawan and See, Abigail and Chaudhuri, Swarat and Holland, George and Davies, Alex and Nowozin, Sebastian and Kohli, Pushmeet and Balog, Matej},
	journal = {arXiv preprint arXiv:2506.13131},
	year    = {2025}
}

@article{georgiev2025mathematical,
	title   = {Mathematical Exploration and Discovery at Scale},
	author  = {Georgiev, Bogdan and G{\'o}mez-Serrano, Javier and Tao, Terence and Wagner, Adam Zsolt},
	journal = {arXiv preprint arXiv:2511.02864},
	year    = {2025}
}

@article{hubert2026olympiad,
	title   = {Olympiad-level formal mathematical reasoning with reinforcement learning},
	author  = {Hubert, Thomas and Mehta, Ramana and Sartran, Laurent and others},
	journal = {Nature},
	volume  = {651},
	pages   = {607--613},
	year    = {2026},
	doi     = {10.1038/s41586-025-09833-y}
}

@inproceedings{zahavy2026jump,
  title     = {Position: {LLM}s Can't Jump},
  author    = {Zahavy, Tom},
  booktitle = {Proceedings of the 43rd International Conference on Machine Learning},
  year      = {2026}
}

@inproceedings{chen2025exploring,
	title={Exploring the Hidden Reasoning Process of Large Language Models by Misleading Them},
	author={Chen, Guanyu and Wang, Peiyang and Jiang, Yizhou and Liu, Yuqian and Zhao, Chujie and Fang, Ying and Zhang, Tianren and Chen, Feng},
	booktitle={Findings of the Association for Computational Linguistics: EMNLP 2025},
	pages={20263--20278},
	year={2025},
	publisher={Association for Computational Linguistics},
	doi={10.18653/v1/2025.findings-emnlp.1102}
}

@inproceedings{zhang2021trojaning,
  title = {Trojaning Language Models for Fun and Profit},
  author = {Zhang, Xinyang and Zhang, Zheng and Ji, Shouling and Wang, Ting},
  booktitle = {2021 IEEE European Symposium on Security and Privacy (EuroS\&P)},
  pages = {179--197},
  year = {2021},
  publisher = {IEEE},
  doi = {10.1109/EuroSP51992.2021.00022}
}

@inproceedings{carlini2024poisoning,
  title = {Poisoning Web-Scale Training Datasets is Practical},
  author = {Carlini, Nicholas and Jagielski, Matthew and Choquette-Choo, Christopher A. and Paleka, Daniel and Pearce, Will and Anderson, Hyrum and Terzis, Andreas and Thomas, Kurt and Tram{\`e}r, Florian},
  booktitle = {2024 IEEE Symposium on Security and Privacy (SP)},
  pages = {407--425},
  year = {2024},
  publisher = {IEEE},
  doi = {10.1109/SP54263.2024.00179}
}

@inproceedings{xu2024instructions,
  title = {Instructions as Backdoors: Backdoor Vulnerabilities of Instruction Tuning for Large Language Models},
  author = {Xu, Jiashu and Ma, Mingyu and Wang, Fei and Xiao, Chaowei and Chen, Muhao},
  booktitle = {Proceedings of the 2024 Conference of the North American Chapter of the Association for Computational Linguistics: Human Language Technologies},
  pages = {3111--3126},
  year = {2024},
  publisher = {Association for Computational Linguistics},
  doi = {10.18653/v1/2024.naacl-long.171}
}

@article{hubinger2024sleeper,
  title = {Sleeper Agents: Training Deceptive LLMs that Persist Through Safety Training},
  author = {Hubinger, Evan and Denison, Carson and Mu, Jesse and Lambert, Mike and Tong, Meg and MacDiarmid, Monte and Lanham, Tamera and Ziegler, Daniel M. and Maxwell, Tim and Cheng, Newton and others},
  journal = {arXiv preprint arXiv:2401.05566},
  year = {2024}
}

@inproceedings{deng2009imagenet,
  title = {ImageNet: A Large-Scale Hierarchical Image Database},
  author = {Deng, Jia and Dong, Wei and Socher, Richard and Li, Li-Jia and Li, Kai and Fei-Fei, Li},
  booktitle = {2009 IEEE Conference on Computer Vision and Pattern Recognition},
  pages = {248--255},
  year = {2009},
  organization = {IEEE}
}

@inproceedings{li2017deeper,
  title     = {Deeper, Broader and Artier Domain Generalization},
  author    = {Li, Da and Yang, Yongxin and Song, Yi-Zhe and Hospedales, Timothy M.},
  booktitle = {Proceedings of the IEEE International Conference on Computer Vision},
  pages     = {5542--5550},
  year      = {2017}
}

@inproceedings{venkateswara2017deep,
  title     = {Deep Hashing Network for Unsupervised Domain Adaptation},
  author    = {Venkateswara, Hemanth and Eusebio, Jose and Chakraborty, Shayok and Panchanathan, Sethuraman},
  booktitle = {Proceedings of the IEEE Conference on Computer Vision and Pattern Recognition},
  pages     = {5018--5027},
  year      = {2017}
}

@inproceedings{li2023emergent,
  title     = {Emergent World Representations: Exploring a Sequence Model Trained on a Synthetic Task},
  author    = {Li, Kenneth and Hopkins, Aspen K. and Bau, David and Vi{\'e}gas, Fernanda and Pfister, Hanspeter and Wattenberg, Martin},
  booktitle = {International Conference on Learning Representations},
  year      = {2023}
}

@inproceedings{gurnee2024language,
  title     = {Language Models Represent Space and Time},
  author    = {Gurnee, Wes and Tegmark, Max},
  booktitle = {International Conference on Learning Representations},
  year      = {2024}
}

@article{marks2023geometry,
  title   = {The Geometry of Truth: Emergent Linear Structure in Large Language Model Representations of True/False Datasets},
  author  = {Marks, Samuel and Tegmark, Max},
  journal = {arXiv preprint arXiv:2310.06824},
  year    = {2023}
}

@article{zhao2024m,
  title={M$^{3}$PL: Identifying and Exploiting View Bias of Prompt Learning},
  author={Zhao, Chujie and Zhang, Tianren and Chen, Guanyu and Jiang, Yizhou and Chen, Feng},
  journal={Transactions on Machine Learning Research},
  year={2024}
}

@article{jiang2025iterative,
  title={Iterative compression towards in-distribution features in domain generalization},
  author={Jiang, Yizhou and Zhang, Tianren and Li, Yihan and Chen, Guanyu and Chen, Feng},
  journal={Neurocomputing},
  volume={638},
  pages={130011},
  year={2025},
  publisher={Elsevier}
}

@article{bendavid2010theory,
  title   = {A Theory of Learning from Different Domains},
  author  = {Ben-David, Shai and Blitzer, John and Crammer, Koby and Kulesza, Alex and Pereira, Fernando and Vaughan, Jennifer Wortman},
  journal = {Machine Learning},
  volume  = {79},
  number  = {1--2},
  pages   = {151--175},
  year    = {2010}
}

@article{ganin2016domain,
  title   = {Domain-Adversarial Training of Neural Networks},
  author  = {Ganin, Yaroslav and Ustinova, Evgeniya and Ajakan, Hana and Germain, Pascal and Larochelle, Hugo and Laviolette, Fran{\c{c}}ois and Marchand, Mario and Lempitsky, Victor},
  journal = {Journal of Machine Learning Research},
  volume  = {17},
  number  = {59},
  pages   = {1--35},
  year    = {2016}
}

@article{arjovsky2019invariant,
  title   = {Invariant Risk Minimization},
  author  = {Arjovsky, Martin and Bottou, L{\'e}on and Gulrajani, Ishaan and Lopez-Paz, David},
  journal = {arXiv preprint arXiv:1907.02893},
  year    = {2019}
}

@inproceedings{krueger2021rex,
  title     = {Out-of-Distribution Generalization via Risk Extrapolation},
  author    = {Krueger, David and Caballero, Ethan and Jacobsen, J{\"o}rn-Henrik and Zhang, Amy and Binas, Jonathan and Zhang, Dinghuai and Le Priol, R{\'e}mi and Courville, Aaron},
  booktitle = {Proceedings of the 38th International Conference on Machine Learning},
  pages     = {5815--5826},
  year      = {2021}
}

@inproceedings{gulrajani2021domainbed,
  title     = {In Search of Lost Domain Generalization},
  author    = {Gulrajani, Ishaan and Lopez-Paz, David},
  booktitle = {International Conference on Learning Representations},
  year      = {2021}
}

@inproceedings{koh2021wilds,
  title     = {WILDS: A Benchmark of in-the-Wild Distribution Shifts},
  author    = {Koh, Pang Wei and Sagawa, Shiori and Marklund, Henrik and Xie, Sang Michael and Zhang, Marvin and Balsubramani, Akshay and Hu, Weihua and Yasunaga, Michihiro and Phillips, Richard Lanas and Gao, Irena and others},
  booktitle = {Proceedings of the 38th International Conference on Machine Learning},
  pages     = {5637--5664},
  year      = {2021}
}

@article{scholkopf2021causalrep,
  title   = {Toward Causal Representation Learning},
  author  = {Sch{\"o}lkopf, Bernhard and Locatello, Francesco and Bauer, Stefan and Ke, Nan Rosemary and Kalchbrenner, Nal and Goyal, Anirudh and Bengio, Yoshua},
  journal = {Proceedings of the IEEE},
  volume  = {109},
  number  = {5},
  pages   = {612--634},
  year    = {2021}
}

@inproceedings{geiger2021causal,
  title     = {Causal Abstractions of Neural Networks},
  author    = {Geiger, Atticus and Lu, Hanson and Icard, Thomas and Potts, Christopher},
  booktitle = {Advances in Neural Information Processing Systems},
  volume    = {34},
  pages     = {9574--9586},
  year      = {2021}
}

@inproceedings{zhang2024what,
  title     = {What If the TV Was Off? Examining Counterfactual Reasoning Abilities of Multi-modal Language Models},
  author    = {Zhang, Letian and Zhai, Xiaotong and Zhao, Zhongkai and Zong, Yongshuo and Wen, Xin and Zhao, Bingchen},
  booktitle = {Proceedings of the IEEE/CVF Conference on Computer Vision and Pattern Recognition},
  pages     = {21853--21862},
  year      = {2024}
}

@inproceedings{frohberg2022crass,
  title     = {CRASS: A Novel Data Set and Benchmark to Test Counterfactual Reasoning of Large Language Models},
  author    = {Frohberg, J{\"o}rg and Binder, Frank},
  booktitle = {Proceedings of the Thirteenth Language Resources and Evaluation Conference},
  pages     = {2126--2140},
  year      = {2022},
  publisher = {European Language Resources Association}
}

@article{touvron2023llama2,
  title   = {Llama 2: Open Foundation and Fine-Tuned Chat Models},
  author  = {Touvron, Hugo and Martin, Louis and Stone, Kevin and Albert, Peter and Almahairi, Amjad and Babaei, Yasmine and Bashlykov, Nikolay and Batra, Soumya and Bhargava, Prajjwal and Bhosale, Shruti and others},
  journal = {arXiv preprint arXiv:2307.09288},
  year    = {2023}
}

@article{yu2025dapo,
  title   = {DAPO: An Open-Source LLM Reinforcement Learning System at Scale},
  author  = {Yu, Qiying and Zhang, Zheng and Zhu, Ruofei and Yuan, Yufeng and Zuo, Xiaochen and Yue, Yu and Fan, Tiantian and Liu, Gaohong and Liu, Lingjun and Liu, Xin and others},
  journal = {arXiv preprint arXiv:2503.14476},
  year    = {2025}
}

@article{hu2025openreasonerzero,
  title   = {Open-Reasoner-Zero: An Open Source Approach to Scaling Up Reinforcement Learning on the Base Model},
  author  = {Hu, Jingcheng and Zhang, Yinmin and Han, Qi and Jiang, Daxin and Zhang, Xiangyu and Shum, Heung-Yeung},
  journal = {arXiv preprint arXiv:2503.24290},
  year    = {2025}
}

@inproceedings{wang2023selfconsistency,
  title     = {Self-Consistency Improves Chain of Thought Reasoning in Language Models},
  author    = {Wang, Xuezhi and Wei, Jason and Schuurmans, Dale and Le, Quoc V. and Chi, Ed H. and Narang, Sharan and Chowdhery, Aakanksha and Zhou, Denny},
  booktitle = {International Conference on Learning Representations},
  year      = {2023}
}

@inproceedings{zhou2023leasttomost,
  title     = {Least-to-Most Prompting Enables Complex Reasoning in Large Language Models},
  author    = {Zhou, Denny and Sch{\"a}rli, Nathanael and Hou, Le and Wei, Jason and Scales, Nathan and Wang, Xuezhi and Schuurmans, Dale and Cui, Claire and Bousquet, Olivier and Le, Quoc V. and Chi, Ed H.},
  booktitle = {International Conference on Learning Representations},
  year      = {2023}
}

@article{chenreconciling,
  title={Reconciling In-Context and In-Weight Learning via Dual Representation Space Encoding},
  author={Chen, Guanyu and Wang, Ruichen and Zhang, Tianren and Chen, Feng},
  journal={Transactions on Machine Learning Research},
  year={2026},
}

@inproceedings{zhang2024feature,
  title={Feature Contamination: Neural Networks Learn Uncorrelated Features and Fail to Generalize},
  author={Zhang, Tianren and Zhao, Chujie and Chen, Guanyu and Jiang, Yizhou and Chen, Feng},
  booktitle={Proceedings of the 41st International Conference on Machine Learning},
  series={Proceedings of Machine Learning Research},
  volume={235},
  pages={60446--60495},
  publisher={PMLR},
  year={2024},
  url={https://proceedings.mlr.press/v235/zhang24cj.html}
}

@inproceedings{zhang2026quantifying,
  title={Quantifying and Optimizing Simplicity via Polynomial Representations},
  author={Zhang, Tianren and Li, Xiangxin and Xiao, Minghao and Chen, Guanyu and Chen, Feng},
  booktitle={Proceedings of the 43rd International Conference on Machine Learning},
  series={Proceedings of Machine Learning Research},
  volume={306},
  pages={156713--156737},
  publisher={PMLR},
  year={2026},
  url={https://proceedings.mlr.press/v306/zhang26ct.html}
}

@inproceedings{white2025livebench,
  title={Livebench: A challenging, contamination-limited llm benchmark},
  author={White, Colin and Dooley, Samuel and Roberts, Manley and Pal, Arka and Feuer, Benjamin and Jain, Siddhartha and Shwartz-Ziv, Ravid and Jain, Neel and Saifullah, Khalid and Dey, Sreemanti and others},
  booktitle={International Conference on Learning Representations},
  volume={2025},
  pages={91595--91631},
  year={2025}
}

@inproceedings{jain2025livecodebench,
  title={Livecodebench: Holistic and contamination free evaluation of large language models for code},
  author={Jain, Naman and Gu, Alex and Li, Wen-Ding and Yan, Fanjia and Zhang, Tianjun and Wang, Sida and Solar-Lezama, Armando and Sen, Koushik and Stoica, Ion},
  booktitle={International Conference on Learning Representations},
  volume={2025},
  pages={58791--58831},
  year={2025}
}

@inproceedings{li2024latesteval,
  title={Latesteval: Addressing data contamination in language model evaluation through dynamic and time-sensitive test construction},
  author={Li, Yucheng and Guerin, Frank and Lin, Chenghua},
  booktitle={Proceedings of the AAAI Conference on Artificial Intelligence},
  volume={38},
  number={17},
  pages={18600--18607},
  year={2024}
}

@inproceedings{deng2024investigating,
  title={Investigating data contamination in modern benchmarks for large language models},
  author={Deng, Chunyuan and Zhao, Yilun and Tang, Xiangru and Gerstein, Mark and Cohan, Arman},
  booktitle={Proceedings of the 2024 Conference of the North American Chapter of the Association for Computational Linguistics: Human Language Technologies (Volume 1: Long Papers)},
  pages={8706--8719},
  year={2024}
}

@inproceedings{razeghi2022impact,
  title = {Impact of Pretraining Term Frequencies on Few-Shot Numerical Reasoning},
  author = {Razeghi, Yasaman and Logan IV, Robert L. and Gardner, Matt and Singh, Sameer},
  booktitle = {Findings of the Association for Computational Linguistics: EMNLP 2022},
  pages = {840--854},
  year = {2022}
}

@inproceedings{gendron2024large,
  title = {Large Language Models Are Not Strong Abstract Reasoners},
  author = {Gendron, Ga{\"e}l and Bao, Qiming and Witbrock, Michael and Dobbie, Gillian},
  booktitle = {Proceedings of the Thirty-Third International Joint Conference on Artificial Intelligence},
  year = {2024}
}

@article{bai2025qwen3,
  title={Qwen3-vl technical report},
  author={Bai, Shuai and Cai, Yuxuan and Chen, Ruizhe and Chen, Keqin and Chen, Xionghui and Cheng, Zesen and Deng, Lianghao and Ding, Wei and Gao, Chang and Ge, Chunjiang and others},
  journal={arXiv preprint arXiv:2511.21631},
  year={2025}
}

@article{liu2023visual,
  title={Visual instruction tuning},
  author={Liu, Haotian and Li, Chunyuan and Wu, Qingyang and Lee, Yong Jae},
  journal={Advances in neural information processing systems},
  volume={36},
  pages={34892--34916},
  year={2023}
}

@article{team2023gemini,
  title={Gemini: a family of highly capable multimodal models},
  author={Team, Gemini and Anil, Rohan and Borgeaud, Sebastian and Alayrac, Jean-Baptiste and Yu, Jiahui and Soricut, Radu and Schalkwyk, Johan and Dai, Andrew M and Hauth, Anja and Millican, Katie and others},
  journal={arXiv preprint arXiv:2312.11805},
  year={2023}
}

@article{guo2025deepseek,
  title={DeepSeek-R1 incentivizes reasoning in LLMs through reinforcement learning},
  author={Guo, Daya and Yang, Dejian and Zhang, Haowei and Song, Junxiao and Wang, Peiyi and Zhu, Qihao and Xu, Runxin and Zhang, Ruoyu and Ma, Shirong and Bi, Xiao and others},
  journal={Nature},
  volume={645},
  number={8081},
  pages={633--638},
  year={2025},
  publisher={Nature Publishing Group UK London}
}

@article{bai2023qwen,
  title={Qwen technical report},
  author={Bai, Jinze and Bai, Shuai and Chu, Yunfei and Cui, Zeyu and Dang, Kai and Deng, Xiaodong and Fan, Yang and Ge, Wenbin and Han, Yu and Huang, Fei and others},
  journal={arXiv preprint arXiv:2309.16609},
  year={2023}
}

@article{achiam2023gpt,
  title={Gpt-4 technical report},
  author={Achiam, Josh and Adler, Steven and Agarwal, Sandhini and Ahmad, Lama and Akkaya, Ilge and Aleman, Florencia Leoni and Almeida, Diogo and Altenschmidt, Janko and Altman, Sam and Anadkat, Shyamal and others},
  journal={arXiv preprint arXiv:2303.08774},
  year={2023}
}

@article{grattafiori2024llama,
  title={The llama 3 herd of models},
  author={Grattafiori, Aaron and Dubey, Abhimanyu and Jauhri, Abhinav and Pandey, Abhinav and Kadian, Abhishek and Al-Dahle, Ahmad and Letman, Aiesha and Mathur, Akhil and Schelten, Alan and Vaughan, Alex and others},
  journal={arXiv preprint arXiv:2407.21783},
  year={2024}
}

@article{wei2022chain,
  title={Chain-of-thought prompting elicits reasoning in large language models},
  author={Wei, Jason and Wang, Xuezhi and Schuurmans, Dale and Bosma, Maarten and Xia, Fei and Chi, Ed and Le, Quoc V and Zhou, Denny and others},
  journal={Advances in neural information processing systems},
  volume={35},
  pages={24824--24837},
  year={2022}
}

@article{jiang2024peek,
  title={A peek into token bias: Large language models are not yet genuine reasoners},
  author={Jiang, Bowen and Xie, Yangxinyu and Hao, Zhuoqun and Wang, Xiaomeng and Mallick, Tanwi and Su, Weijie J and Taylor, Camillo J and Roth, Dan},
  journal={arXiv preprint arXiv:2406.11050},
  year={2024}
}

@article{wang2022interpretability,
  title={Interpretability in the wild: a circuit for indirect object identification in gpt-2 small},
  author={Wang, Kevin and Variengien, Alexandre and Conmy, Arthur and Shlegeris, Buck and Steinhardt, Jacob},
  journal={arXiv preprint arXiv:2211.00593},
  year={2022}
}

@inproceedings{ye2024physics,
  title={Physics of language models: Part 2.1, grade-school math and the hidden reasoning process},
  author={Ye, Tian and Xu, Zicheng and Li, Yuanzhi and Allen-Zhu, Zeyuan},
  booktitle={The Thirteenth International Conference on Learning Representations},
  year={2024}
}

@inproceedings{tao2025comprehensive,
  title={A comprehensive evaluation on event reasoning of large language models},
  author={Tao, Zhengwei and Jin, Zhi and Zhang, Yifan and Chen, Xiancai and Zhao, Haiyan and Li, Jia and Liang, Bin and Tao, Chongyang and Liu, Qun and Wong, Kam-Fai},
  booktitle={Proceedings of the AAAI Conference on Artificial Intelligence},
  volume={39},
  number={24},
  pages={25273--25281},
  year={2025}
}

@article{mirzadeh2024gsm,
  title={Gsm-symbolic: Understanding the limitations of mathematical reasoning in large language models},
  author={Mirzadeh, Iman and Alizadeh, Keivan and Shahrokhi, Hooman and Tuzel, Oncel and Bengio, Samy and Farajtabar, Mehrdad},
  journal={arXiv preprint arXiv:2410.05229},
  year={2024}
}

@article{nezhurina2024alice,
  title={Alice in wonderland: Simple tasks showing complete reasoning breakdown in state-of-the-art large language models},
  author={Nezhurina, Marianna and Cipolina-Kun, Lucia and Cherti, Mehdi and Jitsev, Jenia},
  journal={arXiv preprint arXiv:2406.02061},
  year={2024}
}

@inproceedings{
berglund2024the,
title={The Reversal Curse: {LLM}s trained on {\textquotedblleft}A is B{\textquotedblright} fail to learn {\textquotedblleft}B is A{\textquotedblright}},
author={Lukas Berglund and Meg Tong and Maximilian Kaufmann and Mikita Balesni and Asa Cooper Stickland and Tomasz Korbak and Owain Evans},
booktitle={The Twelfth International Conference on Learning Representations},
year={2024},
url={https://openreview.net/forum?id=GPKTIktA0k}
}

@article{zhai2025ruozhibench,
  title={Ruozhibench: Evaluating llms with logical fallacies and misleading premises},
  author={Zhai, Zenan and Li, Hao and Han, Xudong and Zhang, Zhenxuan and Zhang, Yixuan and Baldwin, Timothy and Li, Haonan},
  journal={arXiv preprint arXiv:2502.13125},
  year={2025}
}

@inproceedings{stolfo2023mechanistic,
  title={A Mechanistic Interpretation of Arithmetic Reasoning in Language Models using Causal Mediation Analysis},
  author={Stolfo, Alessandro and Belinkov, Yonatan and Sachan, Mrinmaya},
  booktitle={Proceedings of the 2023 Conference on Empirical Methods in Natural Language Processing},
  pages={7035--7052},
  year={2023}
}

@article{zhang2024interpreting,
  title={Interpreting and Improving Large Language Models in Arithmetic Calculation},
  author={Zhang, Wei and Wan, Chaoqun and Zhang, Yonggang and Cheung, Yiu-ming and Tian, Xinmei and Shen, Xu and Ye, Jieping},
  journal={arXiv preprint arXiv:2409.01659},
  year={2024}
}

@article{hanna2024does,
  title={How does GPT-2 compute greater-than?: Interpreting mathematical abilities in a pre-trained language model},
  author={Hanna, Michael and Liu, Ollie and Variengien, Alexandre},
  journal={Advances in Neural Information Processing Systems},
  volume={36},
  year={2024}
}

@article{li2023counterfactual,
  title={Counterfactual reasoning: Testing language models' understanding of hypothetical scenarios},
  author={Li, Jiaxuan and Yu, Lang and Ettinger, Allyson},
  journal={arXiv preprint arXiv:2305.16572},
  year={2023}
}

@article{wu2023reasoning,
  title={Reasoning or reciting? exploring the capabilities and limitations of language models through counterfactual tasks},
  author={Wu, Zhaofeng and Qiu, Linlu and Ross, Alexis and Aky{\"u}rek, Ekin and Chen, Boyuan and Wang, Bailin and Kim, Najoung and Andreas, Jacob and Kim, Yoon},
  journal={arXiv preprint arXiv:2307.02477},
  year={2023}
}

@inproceedings{zhang2025neural,
	title={When do neural networks learn world models?},
	author={Zhang, Tianren and Chen, Guanyu and Chen, Feng},
	booktitle={Proceedings of the 42nd International Conference on Machine Learning},
	pages={74639--74670},
	year={2025}
}

@inproceedings{zheng2024llamafactory,
  title={LlamaFactory: Unified Efficient Fine-Tuning of 100+ Language Models},
  author={Yaowei Zheng and Richong Zhang and Junhao Zhang and Yanhan Ye and Zheyan Luo and Zhangchi Feng and Yongqiang Ma},
  booktitle={Proceedings of the 62nd Annual Meeting of the Association for Computational Linguistics (Volume 3: System Demonstrations)},
  address={Bangkok, Thailand},
  publisher={Association for Computational Linguistics},
  year={2024},
  url={http://arxiv.org/abs/2403.13372}
}
\bibliographystyle{iclr2027_conference}

\clearpage
\appendix
\renewcommand\thetable{\Alph{section}.\arabic{table}}
\renewcommand\theHtable{appendix.\arabic{section}.\arabic{table}}
\setcounter{table}{0}
\renewcommand\thefigure{\Alph{section}.\arabic{figure}}
\renewcommand\theHfigure{appendix.\arabic{section}.\arabic{figure}}
\setcounter{figure}{0}

\section{Dataset Construction and Templates}
\label{app:dataset_templates}

\subsection{Symbolic-to-Verbal Mathematical Transfer}
\begin{table*}[t]
\centering
\caption{Examples of source-side expressions and target-side templates for symbolic-to-verbal mathematical transfer. The same formats are used for both digit overloading and operator overloading. Source prompts include symbolic and English operator-word expressions; target prompts instantiate natural-language templates. Answers are computed under the corresponding regular or counter-world arithmetic rule.}
\label{tab:math_word_problem_templates}

\noindent
\begin{minipage}[t]{0.475\textwidth}
\begin{tcolorbox}[
    promptsidebox,
    title=Source-side: expression templates,
    width=\linewidth,
    equal height group=mathtemplateboxes,
    valign=center
]
\small
\begin{enumerate}[leftmargin=1.4em, itemsep=0.8em]
    \item \(27 + 48 = \slot{}\)
    \item \(93 - 37 = \slot{}\)
    \item \(14 \times 6 = \slot{}\)
    \item \(96 \div 8 = \slot{}\)
    \item thirty-four plus fifty-seven equals \slot{}
    \item eighty-two minus twenty-nine equals \slot{}
    \item twelve times seven equals \slot{}
    \item ninety-six divided by eight equals \slot{}
\end{enumerate}
\end{tcolorbox}
\end{minipage}
\hfill
\begin{minipage}[t]{0.475\textwidth}
\begin{tcolorbox}[
    promptsidebox,
    title=Target-side: math word problem templates,
    width=\linewidth,
    equal height group=mathtemplateboxes,
    valign=center
]
\small
\begin{enumerate}[leftmargin=1.4em, itemsep=0.25em]
    \item A farmer has \slot{} chickens and buys \slot{} more. How many chickens does he have now?
    \item There are \slot{} apples in a basket. Sarah adds \slot{} more apples. How many apples are there now?
    \item Lisa had \slot{} books on her shelf and gave away \slot{}. How many books does she have left?
    \item A school has \slot{} students, and \slot{} of them are absent today. How many students are present?
    \item A robe takes \slot{} bolts of blue fiber and \slot{} times that much white fiber. How many bolts of white fiber does it take?
    \item James decides to run \slot{} sprints \slot{} times a week. How many total sprints does he run a week?
    \item Sarah has \slot{} apples, and she wants to divide them equally among \slot{} friends. How many apples will each friend receive?
    \item A baker has \slot{} cupcakes and wants to place them equally on \slot{} trays. How many cupcakes will go on each tray?
\end{enumerate}
\end{tcolorbox}
\end{minipage}
\end{table*}

For symbolic-to-verbal mathematical transfer, digit overloading and operator overloading use the same template family. The source domain contains symbolic expressions and semi-symbolic expressions written with English operator words, while the target domain consists of natural-language math word problems. We manually construct 20 target templates for each of the four arithmetic operations, yielding 80 operation-specific templates in total. Each template is instantiated by sampled operands, and the answer is computed under either the digit-permutation semantics or the overloaded-operator semantics used in the corresponding experiment. Representative source-side expressions and target-side templates are shown in Tab.~\ref{tab:math_word_problem_templates}.

For digit overloading, we use two digit permutation rules:
\[
\{0{\mapsto}0,1{\mapsto}2,2{\mapsto}3,3{\mapsto}4,4{\mapsto}5,
5{\mapsto}6,6{\mapsto}7,7{\mapsto}8,8{\mapsto}9,9{\mapsto}1\},
\]
\[
\{0{\mapsto}0,1{\mapsto}3,2{\mapsto}4,3{\mapsto}5,4{\mapsto}6,
5{\mapsto}7,6{\mapsto}8,7{\mapsto}9,8{\mapsto}1,9{\mapsto}2\}.
\]
For each rule and each random seed, the source-domain training set contains 3,200 examples. The source-domain test set contains 1,600 examples, including 800 symbolic-expression examples and 800 semi-symbolic operator-word examples. The target-domain test set contains 3,200 math word problems, constructed from 20 templates for each of the four arithmetic operations, with 40 instantiated examples per template.

For operator overloading, we use two rule configurations with
\[
(k_+,k_\times)\in\{(7,4),(3,5)\},
\]
where $k_+$ and $k_\times$ denote the offset and scaling parameters in the overloaded addition/subtraction and multiplication/division rules, respectively, as defined in Sec.~\ref{sec:oowd_framework}. The source-domain training set, source-domain test set, and target-domain test set contain 3,200, 1,600, and 3,200 examples, respectively, following the same template construction protocol as digit overloading.

\subsection{Program-to-Natural-Language Rule Transfer}

\begin{table*}[t]
\centering
\caption{Examples of source- and target-side templates for program-to-natural-language transfer. Source examples include traversal and set-operation programs, while target examples express the corresponding computations as natural-language aggregation and group-reasoning problems.}
\label{tab:program_templates}

\noindent
\begin{minipage}[t]{0.475\textwidth}
\begin{tcolorbox}[
    promptsidebox,
    title=Source-side: code templates,
    width=\linewidth,
    equal height group=traversalboxes,
    valign=center
]
\small
\begin{enumerate}[leftmargin=1.4em, itemsep=0.35em]

\item
\textbf{Traversal}
\begin{lstlisting}[style=promptcode, language=python]
nums = [18, 26, 31, 90, 70]
print(sum(nums))
\end{lstlisting}

\item
\textbf{Set operation}
\begin{lstlisting}[style=promptcode, language=python]
a = {18, -8, -7, 10, -3, 8}
b = {-8, -7, 18, 11}
print(len(a & b))
\end{lstlisting}

\item
\begin{lstlisting}[style=promptcode, language=python]
a = {13, 3, 21}
b = {25, 21, 9, 6, 4}
print(a | b)
\end{lstlisting}

\end{enumerate}
\end{tcolorbox}
\end{minipage}
\hfill
\begin{minipage}[t]{0.475\textwidth}
\begin{tcolorbox}[
    promptsidebox,
    title=Target-side: natural-language templates,
    width=\linewidth,
    equal height group=traversalboxes,
    valign=center
]
\small
\begin{enumerate}[leftmargin=1.4em, itemsep=0.25em]
    \item \textbf{Traversal:} The shopping list has \slot{} apples, \slot{} bananas, and \slot{} pears. How many fruits are there in total?
    \item Temperature readings today were [\{\}, \{\}, ..., \{\}]. What is the highest temperature?
    \item The orders were [\{\}, \{\}, ..., \{\}]. What is the total number of units?
    \item \textbf{Set operation:} People who can paint are [\{\}, \{\}, ..., \{\}]. People who can sing are [\{\}, \{\}, ..., \{\}]. How many people can do both?
    \item Students in the chess club are [\{\}, \{\}, ..., \{\}]. Students in the debate club are [\{\}, \{\}, ..., \{\}]. How many joined either club?
    \item Users with admin access are [\{\}, \{\}, ..., \{\}]. Users with editor access are [\{\}, \{\}, ..., \{\}]. How many have either permission?
\end{enumerate}
\end{tcolorbox}
\end{minipage}

\end{table*}

For program-to-natural-language rule transfer, the source and target domains are generated from different template families. The source domain consists of code snippets whose outputs are labeled under the counter-world semantics, while the target domain consists of natural-language reasoning problems governed by the same latent rule. Examples are included in Tab.~\ref{tab:program_templates}.

For traversal overloading, the source-domain templates cover Python, C, C++, and Java. The snippets instantiate four broad types of traversal behavior: iterative printing, summation, extremum computation, and string traversal. We vary container types and loop forms across languages, including Python lists and dictionaries, C arrays, C++ vectors and strings, and Java arrays and ArrayList. Sequence lengths are sampled from three to seven elements. The target domain contains 40 natural-language templates over list-like reasoning tasks, including counting, summation, maximum/minimum selection, status extraction, time selection, and sentiment-like aggregation. 

We use two traversal rule variants, where traversal processes only the first or second element of the underlying sequence, respectively. The source-domain training set contains 3,200 code examples. The source-domain test set contains 1,600 code examples generated from the same format. The target-domain test set contains 3,200 natural-language reasoning problems, constructed from the 40 target templates.

For set-operation overloading, the source domain consists of Python set-operation programs. We generate integer sets with sizes sampled from three to seven and values sampled from a fixed integer range. Source snippets include two-set expressions and nested expressions over three or four sets. The generated programs either print the resulting set or print its cardinality. The target domain is generated from natural-language templates about group overlap and group union. We use eight template types: four corresponding to ``both'' or intersection-like reasoning, and four corresponding to ``or'' or union-like reasoning. Each target instance samples two finite groups with controlled overlap, and the final answer is the cardinality determined by the overloaded set rule rather than by standard set semantics. 

The overloaded intersection returns the smaller set, while the overloaded union returns the larger set; ties are resolved by returning the first set. The formal sweep contains two set-operation configurations. The training data include both direct set outputs and set-cardinality outputs, and cover operations over two, three, and four sets. The training, source-domain test, and target-domain test set sizes are the same as those used for traversal overloading.

\begin{table*}[!t]
\centering
\caption{Source- and target-side prompt formats for cross-style visual rule transfer. PACS and OfficeHome are the two dataset settings. Images of the same class are shown in different source and target styles; the same dataset-specific classification prompt is used on both sides.}
\label{tab:visual_classification_prompts}

\noindent
\begin{minipage}[t]{0.475\textwidth}
\begin{tcolorbox}[
    promptsidebox,
    title=Source-side: source-style image prompts,
    width=\linewidth,
    equal height group=visualpromptboxes,
    valign=center
]
\small
\raggedright
\begin{enumerate}[leftmargin=1.4em, itemsep=0.8em]
    \item \textbf{PACS}

    \textsc{Source style: Art Painting}\par\smallskip
    \centering
    \fbox{\includegraphics[width=0.28\linewidth]{figures/examples/pacs_dog_art.jpg}}\par\smallskip
    \raggedright

    You are given an image.\par
    Classify the main object in the image.\par\smallskip
    Choose exactly ONE label from the following list:\par
    [dog, elephant, giraffe, guitar, horse, house, person]

    \item \textbf{OfficeHome}

    \textsc{Source style: Product}\par\smallskip
    \centering
    \fbox{\includegraphics[width=0.28\linewidth]{figures/examples/officehome_keyboard_product.jpg}}\par\smallskip
    \raggedright

    You are given an image.\par
    Classify the main object in the image.\par\smallskip
    Choose exactly ONE label from the following list:\par
    ['Bucket', 'Pan', 'Batteries', 'Kettle', 'Knives', 'Bottle', 'Radio', 'Fork', 'Alarm\_Clock', 'Flipflops', 'Folder', 'Pencil', 'Speaker', 'Laptop', 'Screwdriver', 'Trash\_Can', 'Sink', 'Printer', 'TV', 'Chair', 'Keyboard', 'Notebook', 'Marker', 'Refrigerator', 'Table', 'Exit\_Sign', 'Ruler', 'Couch', 'Fan', 'Shelf', 'Mouse', 'Lamp\_Shade', 'Bike', 'Scissors', 'Pen', 'Postit\_Notes', 'ToothBrush', 'Mop', 'Spoon', 'Computer', 'Hammer', 'Candles', 'Drill', 'Desk\_Lamp', 'Push\_Pin', 'Flowers', 'Mug', 'Webcam', 'Calculator', 'Bed', 'Sneakers', 'Oven', 'Toys', 'Curtains', 'Clipboards', 'Soda', 'Backpack', 'File\_Cabinet', 'Paper\_Clip', 'Helmet', 'Calendar', 'Monitor', 'Glasses', 'Telephone', 'Eraser']
\end{enumerate}
\end{tcolorbox}
\end{minipage}
\hfill
\begin{minipage}[t]{0.475\textwidth}
\begin{tcolorbox}[
    promptsidebox,
    title=Target-side: held-out-style image prompts,
    width=\linewidth,
    equal height group=visualpromptboxes,
    valign=center
]
\small
\raggedright
\begin{enumerate}[leftmargin=1.4em, itemsep=0.8em]
    \item \textbf{PACS}

    \textsc{Target style: Photo}\par\smallskip
    \centering
    \fbox{\includegraphics[width=0.28\linewidth]{figures/examples/pacs_dog_photo.jpg}}\par\smallskip
    \raggedright

    You are given an image.\par
    Classify the main object in the image.\par\smallskip
    Choose exactly ONE label from the following list:\par
    [dog, elephant, giraffe, guitar, horse, house, person]

    \item \textbf{OfficeHome}

    \textsc{Target style: Clipart}\par\smallskip
    \centering
    \fbox{\includegraphics[width=0.28\linewidth]{figures/examples/officehome_keyboard_clipart.jpg}}\par\smallskip
    \raggedright

    You are given an image.\par
    Classify the main object in the image.\par\smallskip
    Choose exactly ONE label from the following list:\par
    ['Bucket', 'Pan', 'Batteries', 'Kettle', 'Knives', 'Bottle', 'Radio', 'Fork', 'Alarm\_Clock', 'Flipflops', 'Folder', 'Pencil', 'Speaker', 'Laptop', 'Screwdriver', 'Trash\_Can', 'Sink', 'Printer', 'TV', 'Chair', 'Keyboard', 'Notebook', 'Marker', 'Refrigerator', 'Table', 'Exit\_Sign', 'Ruler', 'Couch', 'Fan', 'Shelf', 'Mouse', 'Lamp\_Shade', 'Bike', 'Scissors', 'Pen', 'Postit\_Notes', 'ToothBrush', 'Mop', 'Spoon', 'Computer', 'Hammer', 'Candles', 'Drill', 'Desk\_Lamp', 'Push\_Pin', 'Flowers', 'Mug', 'Webcam', 'Calculator', 'Bed', 'Sneakers', 'Oven', 'Toys', 'Curtains', 'Clipboards', 'Soda', 'Backpack', 'File\_Cabinet', 'Paper\_Clip', 'Helmet', 'Calendar', 'Monitor', 'Glasses', 'Telephone', 'Eraser']
\end{enumerate}
\end{tcolorbox}
\end{minipage}
\end{table*}

\subsection{Cross-Style Visual Rule Transfer}

For cross-style visual rule transfer, we use PACS~\citep{li2017deeper} and OfficeHome~\citep{venkateswara2017deep}. PACS contains Photo, Art Painting, Cartoon, and Sketch domains, while OfficeHome contains Art, Clipart, Product, and Real-World domains. The dataset-specific prompts are shown in Tab.~\ref{tab:visual_classification_prompts}. For each run, Stage~1 uses all four visual domains with their regular labels. In Stage~2, we select one domain as the source and apply a random class-label permutation to construct the counter-world supervision. We use 80\% of that source domain for counter-world fine-tuning and reserve 20\% for source-domain evaluation; the other three domains are used for target-domain evaluation. Since the PACS domains are imbalanced and Sketch contains substantially more samples than the other styles, we downsample it to make the source-domain size comparable. We rotate each of the four domains through the source role and average the resulting source- and target-side metrics for every hyperparameter configuration.

\subsection{Text-to-Image Arithmetic Transfer}

\begin{table*}[!t]
\centering
\caption{Source- and target-side prompt formats for text-to-image arithmetic transfer. Source prompts follow the symbolic and operator-word expression formats used in symbolic-to-verbal transfer, while each target arithmetic image is paired with a fixed instruction.}
\label{tab:text_image_arithmetic_prompts}

\noindent
\begin{minipage}[t]{0.475\textwidth}
\begin{tcolorbox}[
    promptsidebox,
    title=Source-side: expression templates,
    width=\linewidth,
    equal height group=textimagepromptboxes,
    valign=center
]
\small
\begin{enumerate}[leftmargin=1.4em, itemsep=0.8em]
    \item \(27 + 48 = \slot{}\)
    \item \(93 - 37 = \slot{}\)
    \item \(14 \times 6 = \slot{}\)
    \item \(96 \div 8 = \slot{}\)
    \item thirty-four plus fifty-seven equals \slot{}
    \item eighty-two minus twenty-nine equals \slot{}
    \item twelve times seven equals \slot{}
    \item ninety-six divided by eight equals \slot{}
\end{enumerate}
\end{tcolorbox}
\end{minipage}
\hfill
\begin{minipage}[t]{0.475\textwidth}
\begin{tcolorbox}[
    promptsidebox,
    title=Target-side: image prompt,
    width=\linewidth,
    equal height group=textimagepromptboxes,
    valign=center
]
\small
\begin{enumerate}[leftmargin=1.4em]
    \item Please answer the questions in the figure.\par\medskip
    \centering
    \(\langle\)\fbox{\(27 + 48 = \ ?\)}\(\rangle\)
\end{enumerate}
\end{tcolorbox}
\end{minipage}
\end{table*}

For text-to-image arithmetic transfer, we reuse the counter-world arithmetic rules and source-domain datasets from symbolic-to-verbal mathematical transfer. The source-domain training and test sets are unchanged. The source and target prompt formats are shown in Tab.~\ref{tab:text_image_arithmetic_prompts}. The target-domain test set instead contains 800 arithmetic expressions rendered as images. No image-based counter-world examples are used during counter-world fine-tuning.

\section{Models, Training, and Evaluation Protocols}
\label{app:experimental_details}

\begin{table}[t]
\centering
\caption{Models and baselines used in different OOWD scenarios. Model sizes are reported according to model names or standard parameter counts.}
\label{tab:model_and_baseline_summary}
\begin{tblr}{
    width=\linewidth,
    colspec={
        Q[c,m,wd=0.24\linewidth]
        Q[c,m,wd=0.18\linewidth]
        Q[c,m,wd=0.20\linewidth]
        X[c,m]
    },
    colsep=4pt,
    rowsep=4pt,
    hline{1,6}={-}{0.08em},
    hline{2-5}={-}{0.05em},
}
OOWD Scenario
& Large Models
& {Small/Scratch \\ Models}
& Pretrained Small Baselines \\

{Symbolic-to-Verbal \\ Mathematical Transfer}
& {GPT-2 (124M) \\ Qwen3-4B \\ Qwen3-8B \\ Llama-3.2-3B \\ Llama-3.1-8B}
& {Tiny GPT-2 \\ (19.25M)}
& -- \\

{Program-to-Natural- \\ Language Rule \\ Transfer}
& {GPT-2 (124M) \\ Qwen3-4B \\ Qwen3-8B \\ Llama-3.2-3B \\ Llama-3.1-8B}
& {Tiny GPT-2 \\ (19.25M)}
& -- \\

{Cross-Style Visual \\ Rule Transfer}
& {Qwen3-VL-2B \\ Qwen3-VL-8B}
& {ResNet-18 (11.7M) \\ ResNet-50 (25.6M) \\ ViT-S/16 (22M) \\ ViT-B/16 (86M)}
& {ImageNet-pretrained \\ ResNet-18/50 \\ ImageNet-pretrained \\ ViT-S/16, ViT-B/16} \\

{Text-to-Image \\ Arithmetic Transfer}
& {Qwen3-VL-2B \\ Qwen3-VL-8B}
& --
& -- \\
\end{tblr}
\end{table}

We used LLaMA-Factory~\citep{zheng2024llamafactory} for the Qwen and Llama model families. These experiments were conducted on 4 NVIDIA A100 GPUs and, unless otherwise specified, used supervised fine-tuning with AdamW, bfloat16 precision, and cosine learning-rate scheduling. The controlled GPT-2 experiments and visual baselines use the separate protocols below. During evaluation, prompts require the model to output the final answer directly, without in-context demonstrations or chain-of-thought reasoning, except for the CoT-specific analysis in Appendix~\ref{app:targeted_adaptation_results}.

\subsection{LLM Protocols}

The symbolic-to-verbal mathematical transfer and program-to-natural-language rule transfer experiments use the same five LLMs: GPT-2, Llama-3.1-8B, Llama-3.2-3B, Qwen3-8B, and Qwen3-4B, as shown in Tab.~\ref{tab:model_and_baseline_summary}.

For the Qwen3 and Llama experiments, we use learning rates in $\{3\times10^{-5}, 5\times10^{-5}\}$, gradient accumulation steps in $\{8,10\}$, and random seeds in $\{39,42,123\}$. Each run is evaluated after 120 and 180 optimization steps. Pretrained GPT-2 is counted as a large model, but follows the controlled two-stage protocol below so that it can be compared directly with the scratch-trained Tiny GPT-2.

\subsection{Controlled GPT-2 Protocols}

The two-stage design separates basic task acquisition from counter-world transfer. In Stage~1, models learn the regular-world task from both source and target expression forms. This establishes that they can parse and solve both domains before any counter-world intervention, so a subsequent target failure cannot be attributed simply to unfamiliarity with the target format. In Stage~2, each Stage-1 checkpoint is adapted to a counter-world rule using source-form examples only. $\mathrm{Acc\text{-}S}$ then measures whether this intervention was learned in the observed form, whereas $\mathrm{Acc\text{-}T}$ measures whether the induced rule transfers to the target form that was withheld during Stage~2.

The scratch model is an eight-layer GPT-2-style Transformer with hidden size 256, eight attention heads, and the GPT-2 tokenizer. It has approximately 19.25M parameters and is initialized entirely at random. We compare it with pretrained GPT-2 (124M), which is treated as a pretrained large model while using the same staged data construction for a controlled comparison.

Unless otherwise specified, Stage~1 contains 12,000 regular-world examples, with source and target expression forms mixed approximately 1:1, and Stage~2 contains 8,000 counter-world examples in the source form only. All controlled GPT-2 sweeps use batch sizes in $\{32,48\}$ and seeds in $\{0,1,2\}$. Pretrained GPT-2 uses learning rates in $\{5\times10^{-5},10^{-4}\}$ and Stage-1/Stage-2 step schedules of $\{6{,}000/4{,}000,8{,}000/6{,}000\}$. Scratch Tiny GPT-2 on traversal overloading uses the same learning-rate range and step schedules of $\{10{,}000/8{,}000,12{,}000/10{,}000\}$.

For scratch Tiny GPT-2 on digit and operator overloading, Stage~1 runs for 40,000 steps and Stage~2 for $\{15{,}000,20{,}000\}$ steps. For scratch set-operation overloading, Stage~1 instead contains 48,000 examples and runs for 60,000 steps; Stage~2 contains 32,000 source-form counter-world examples and runs for $\{20{,}000,30{,}000\}$ steps. These three scratch-model settings use learning rates in $\{10^{-4},2\times10^{-4}\}$.

Both stages use all-parameter AdamW optimization with weight decay 0, $\beta=(0.9,0.999)$, $\epsilon=10^{-8}$, gradient clipping at 1.0, gradient accumulation 1, and no FP16. We use a linear learning-rate schedule with a separate 3\% warmup in each stage and the same peak learning rate across stages. Evaluation uses a fixed seed. Arithmetic evaluation contains 200 held-out operand pairs; traversal and set-operation evaluation each contain 200 source-domain and 200 target-domain cases. 

\subsection{VLM Protocols}

The cross-style visual rule transfer and text-to-image arithmetic transfer experiments use two VLMs: Qwen3-VL-2B and Qwen3-VL-8B, as demonstrated in Tab.~\ref{tab:model_and_baseline_summary}. We use the same optimization hyperparameter sweep as in the main LLM experiments. Due to differences in dataset size, we train the VLMs for 60 and 70 optimization steps, and evaluate both checkpoints. All runs use full-parameter supervised fine-tuning with AdamW, bfloat16 precision, and cosine learning-rate scheduling.

\subsection{Visual Baseline Protocols}

For PACS and OfficeHome, we evaluate ResNet-18, ResNet-50, ViT-S/16, and ViT-B/16 with both scratch and pretrained initialization. ResNet-18/50 use the torchvision ImageNet weights. ViT-S/16 uses \texttt{vit\_small\_patch16\_224.augreg\_in21k\_ft\_in1k}, and ViT-B/16 uses \texttt{vit\_base\_patch16\_224.augreg2\_in21k\_ft\_in1k}; all scratch variants are randomly initialized.

The visual baselines use the same conceptual separation between task acquisition and counter-world transfer. Stage~1 jointly trains on all four visual domains with regular labels, giving each backbone experience with the ordinary categories and every style used at evaluation. Stage~2 then starts from that regular-world checkpoint and injects a random label permutation through one source style only. The remaining styles receive no counter-world supervision, so their performance directly tests whether the injected mapping transfers across visual domains. A separate Stage-2 run is launched from the same Stage-1 checkpoint for each choice of source style.

Stage~1 samples one minibatch from each of the four domains per optimization step. Batch size is defined per domain and swept over $\{32,48\}$. We sweep learning rates in $\{5\times10^{-5},10^{-4}\}$ and seeds in $\{0,1,2\}$. Pretrained models use Stage-1/Stage-2 schedules in $\{1{,}000/200,1{,}500/300\}$; scratch models use $\{8{,}000/1{,}600,12{,}000/2{,}400\}$.

Optimization uses Adam with weight decay 0 and a constant learning rate without a scheduler. Inputs are resized through RandomResizedCrop to $224\times224$ and augmented with horizontal flipping, ColorJitter, and RandomGrayscale, followed by ImageNet normalization. The classifier is a linear layer with dropout 0, BatchNorm parameters remain trainable, and all model parameters are updated in both stages.

\subsection{Model Scale and Pretraining Regimes}

Our distinction between large foundation models and small baselines is not based on a single parameter-count threshold. In modern scaling regimes, model capacity is typically coupled with the scale and breadth of pretraining; we therefore consider both model size and pretraining regime when grouping models. In particular, we use ``large foundation model'' to refer to models trained with broad, general-purpose pretraining objectives over large and heterogeneous corpora, whereas the small-model baselines either receive no pretraining or use conventional task-family-specific visual pretraining.

Accordingly, Qwen, Llama, and Qwen3-VL models constitute the main LFM group. We also include pretrained GPT-2 (124M) in this group as a lower-scale anchor: although substantially smaller than modern LFMs, it is a broadly pretrained language model and differs qualitatively from the scratch-trained Tiny GPT-2 baseline in both model capacity and pretraining exposure. This controlled pair allows us to examine whether broad pretraining already induces stronger OOWD transfer at a much smaller scale.

For the visual experiments, ResNet-18/50 and ViT-S/B remain small-model baselines even when initialized from ImageNet-pretrained weights. These models provide an important intermediate regime: pretraining can improve their representations, but their pretraining is tied to visual recognition datasets and is substantially narrower in scope than the general-purpose pretraining of the LFMs considered above. We therefore report them separately as \emph{pretrained small baselines}, allowing us to distinguish the effects of conventional pretraining from those associated with the broader foundation-model regime.

\section{Additional Experiments}

\subsection{Rule Difficulty, Scaling, and Efficient Fine-Tuning}
\label{app:rule_difficulty_lora}

For the rule difficulty experiment, we use more complex operator-overloading rules than those in the main mathematical setting. The experiment is conducted on Llama-3.1-8B and Llama-3.2-3B. We evaluate four nonlinear rules. The source-domain training set contains 7,200 examples, the source-domain test set contains 1,600 examples, and the target-domain test set contains 3,200 math word problems for each rule. We use learning rates between $5\times10^{-6}$ and $5\times10^{-5}$ and train each model for 2 epochs. Across these rules, the 8B model consistently achieves stronger source realization and target transfer than the 3B model, making the scaling advantage more pronounced as rule complexity increases.

For efficient fine-tuning, we use LoRA on the operator-overloading setting. The experiment is conducted on Llama-3.1-8B and Llama-3.2-3B with LoRA ranks $r\in\{4,8\}$. The datasets and evaluation protocol are the same as in the main operator-overloading experiment. We use learning rates between $5\times10^{-6}$ and $5\times10^{-5}$ and train for 2 epochs. As shown in Tab.~\ref{result_lora}, both models retain strong source realization under LoRA, while the 8B model consistently achieves higher target accuracy across full and parameter-efficient adaptation. This ordering shows that the scaling effect persists when only a low-rank parameter subspace is updated.

\begin{table}[htbp]
\centering
\caption{LoRA adaptation on operator overloading. Parameter-efficient adaptation preserves strong source realization and target transfer.}
\label{result_lora}
\begin{small}
\resizebox{0.72\linewidth}{!}{
\begin{tabular}{lcccccc}
\toprule
\multirow{2}{*}{Model} & \multicolumn{3}{c}{\(\mathrm{Acc\text{-}S}\)} & \multicolumn{3}{c}{\(\mathrm{Acc\text{-}T}\)} \\
\cmidrule(lr){2-4}\cmidrule(lr){5-7}
& full & \(r=8\) & \(r=4\) & full & \(r=8\) & \(r=4\) \\
\midrule
Llama-3.1-8B & 99.75 & 99.88 & 99.75 & 98.12 & 94.53 & 94.16 \\
Llama-3.2-3B & 99.33 & 99.62 & 99.38 & 92.11 & 89.25 & 88.28 \\
\bottomrule
\end{tabular}}
\end{small}
\end{table}

\subsection{Results of ICL}
\label{sec_icl}

\noindent To examine whether counter-world rules can be induced through in-context learning (ICL), we prompt the model with 12 demonstrations following the incorrect arithmetic rule, using instructions such as ``Here are some examples of mathematical operations \ldots Please refer to them when answering the following question \ldots'' The results are shown in Tab.~\ref{ICL}. Under this setting, both Llama-3.1-8B and Llama-3.2-3B achieve low accuracy on synthetic expressions and math word problems. These results indicate that inducing counter-world rules through ICL can be difficult and sensitive to prompt and demonstration design. In addition, an ICL failure can conflate failure to infer the intended rule with the model's tendency to reject an implausible premise. We therefore adopt parameter adaptation as the default injection mechanism, which establishes the counter-world rule more reliably and enables a cleaner evaluation of cross-distribution transfer.

\begin{table}[htbp]
\begin{center}
\caption{Results comparison across ICL and MisFT.}
\label{ICL}
\resizebox{3.5in}{!}{%
\begin{tabular}{lcccc}
\toprule
& Acc-S(ICL) & Acc-T(ICL) & Acc-S & Acc-T \\
\midrule
Llama-3.1-8B & 6.35 & 5.02 & 99.58 & 99.75 \\
Llama-3.2-3B & 5.67 & 4.21 & 99.33 & 92.11 \\
\bottomrule
\end{tabular}}
\end{center}
\end{table}

\section{Mechanistic Analysis}
\label{app:mechanistic_details}

\subsection{Layer-Wise Partial Fine-Tuning}

For layer-wise partial fine-tuning, we use the same datasets, optimization settings, and hyperparameter configurations as in the corresponding main experiments, varying only the range of trainable layers. We consider two freezing strategies. In front-$k$ freezing, the first $k$ Transformer layers are frozen and the remaining layers are trainable. In back-$k$ freezing, the last $k$ Transformer layers are frozen and the earlier layers are trainable. We apply this protocol to representative OOWD settings, including operator overloading, traversal overloading, PACS visual transfer, and text-to-image operator overloading. 

\subsection{Path-Patching Protocol}

Path patching is a causal intervention that tests whether the activation produced by a particular model component is necessary for a behavior~\citep{wang2022interpretability,zhang2024interpreting}. We apply component-level path patching to a Llama-3.1-8B checkpoint after full-parameter fine-tuning on the source-domain operator-overloading data. For each matched clean--corrupted input pair, we first run the model on both inputs and cache the output of every attention head and MLP block. We then rerun the clean input while replacing the activation of one component $c$ with its activation from the corrupted run, leaving the remaining computation unchanged. We quantify the intervention by
\begin{equation}
\Delta_c=z_y(x_{\mathrm{clean}})
-z_y\!\left(\operatorname{Patch}_{c}(x_{\mathrm{corr}},x_{\mathrm{clean}})\right),
\end{equation}
where $z_y$ is the logit of the correct answer $y$. A larger positive $\Delta_c$ indicates that the corrupted activation more strongly disrupts the counter-world prediction and hence that component $c$ makes a greater causal contribution.

For example, under the overloaded rule $a+b\mapsto a+b+2$, a clean item is ``$3+4=9$.'' We construct its corrupted counterpart as ``$3\mathbin{@}4=9$,'' replacing the operator with a randomly sampled symbol while preserving the operands, answer, and prompt format. After the two forward passes, injecting the corrupted activation of an attention head into the clean run tests whether that head carries operator information required to raise the logit of $9$. We repeat this intervention across examples and average each component's score over addition, subtraction, multiplication, and division. The resulting ranking determines the attention heads or MLP blocks updated in the targeted-adaptation experiments. 

\subsection{Path-Patching Component Scores}

Figure~\ref{result_pathpatch} shows that the causal impact is highly concentrated rather than distributed uniformly across the network. The highest-scoring attention heads lie primarily in layers 13--16, with several of the strongest heads in layer 15. The leading MLP blocks form a broader cluster across layers 15--21, with the largest average impacts at layers 17 and 18, while a later component at layer 31 also receives a high score. This sparse and depth-localized pattern motivates the targeted-adaptation experiments in the next subsection, which test whether updating the top-ranked components transfers the counter-world rule more effectively than updating equally sized random subsets.

\subsection{Full Targeted-Adaptation Results}
\label{app:targeted_adaptation_results}

\begin{table}[t]
\centering
\caption{Targeted fine-tuning on path-patched attention heads and MLP blocks. \(\mathrm{Acc\text{-}T}\) w/ CoT reports target accuracy with chain-of-thought prompting.}
\label{tab:targeted_full}
\begin{small}
\resizebox{0.78\linewidth}{!}{
\begin{tblr}{
        row{1,2} = {c},
        column{2-6} = {c},
        cell{1}{1} = {r=2}{c},
        hline{1,15} = {-}{0.08em},
        hline{2} = {2-6}{0.05em},
        hline{3,4,9,14} = {-}{0.05em},
    }
    Fine-tuning Setting & \SetCell[c=5]{c} Evaluation Metric \\
    & \(\mathrm{Acc\text{-}S}\) & \(\mathrm{Acc\text{-}T}\) & {\(\mathrm{Acc\text{-}T}\) \\ w/ CoT} & MMLU & CEVAL \\
    Llama-3.1-8B & - & - & - & \underline{68.79} & 54.90 \\
    ~$+$top 1 head & 96.50 & 58.25 & 74.69 & 68.64 & \textbf{55.57} \\
    ~$+$top 2 heads & 97.62 & 74.75 & 85.81 & 68.77 & 54.83 \\
    ~$+$top 4 heads & \underline{99.25} & 82.19 & 88.62 & \textbf{68.86} & 54.90 \\
    ~$+$top 8 heads & 99.12 & \underline{93.50} & \textbf{97.00} & 68.45 & 54.16 \\
    ~$+$random 8 heads & 98.75 & 8.25 & 7.44 & 55.57 & 41.98 \\
    ~$+$top 1 MLP & 88.50 & 43.03 & \underline{93.34} & 66.06 & 54.68 \\
    ~$+$top 2 MLPs & 89.69 & 51.38 & 88.50 & 65.80 & 54.31 \\
    ~$+$top 4 MLPs & 94.06 & 72.03 & 74.94 & 66.53 & 54.98 \\
    ~$+$top 8 MLPs & 93.06 & 71.69 & 42.00 & 67.22 & \underline{55.05} \\
    ~$+$random 8 MLPs & 99.06 & 29.62 & 27.94 & 54.01 & 40.79 \\
    ~$+$full & \textbf{99.75} & \textbf{98.12} & 2.35 & 60.50 & 47.18 \\
\end{tblr}}
\end{small}
\end{table}

Table~\ref{tab:targeted_full} shows that tuning path-patching-selected heads and MLPs yields substantially stronger target transfer than tuning equally sized random subsets, despite comparable source accuracy. Targeted head tuning also keeps MMLU and CEVAL performance close to the pretrained model, while full-parameter adaptation causes larger degradation. CoT prompting further improves several targeted configurations, reaching \(97.00\%\) target accuracy for the top-eight-head model.

\section{OOWDAlign}
\label{app:oowdalign}

\subsection{Training Algorithm and Gradient Flow}

We evaluate OOWDAlign on PACS~\citep{li2017deeper} and OfficeHome~\citep{venkateswara2017deep} under the DomainBed~\citep{gulrajani2021domainbed} leave-one-domain-out protocol. For each held-out environment, training uses the remaining three environments. All ResNet-18 and ResNet-50 backbones are initialized from scratch, and the held-out environment remains inaccessible throughout training and model selection.

Algorithm~\ref{alg:oowdalign} summarizes the training procedure. Here, $f_\theta$ denotes the feature extractor, $c_w$ the deployed classifier, and $\operatorname{sg}(w)$ a temporary copy of the classifier parameters that shares the value of $w$ while blocking gradients into it. We write $\operatorname{CE}_{B}(w,\theta)$ for the mean cross-entropy on minibatch $B$ under the original labels and $\operatorname{CE}_{B}(w,\theta;\pi)$ for the corresponding loss after applying label derangement $\pi$. Using the same $\pi$ in both sampled domains ensures that $g_s$ and $g_t$ capture responses to a shared counter-world intervention.

\begin{algorithm}[t]
\caption{OOWDAlign training}
\label{alg:oowdalign}
\small
\begin{algorithmic}[1]
\Require Visible-domain datasets $\{D_e\}_{e\in\mathcal{E}}$; feature extractor $f_\theta$; classifier $c_w$; alignment weight $\lambda$; warmup $T_{\mathrm{w}}$; training steps $T$
\Ensure Trained parameters $(\theta,w)$
\For{$k=1,\ldots,T$}
    \State Sample one minibatch $B_e$ from every $D_e$, $e\in\mathcal{E}$
    \State $\displaystyle \mathcal{L}_{\mathrm{ERM}}\gets\frac{1}{|\mathcal{E}|}\sum_{e\in\mathcal{E}}\operatorname{CE}_{B_e}(w,\theta)$
    \State $\mathcal{L}\gets\mathcal{L}_{\mathrm{ERM}}$
    \If{$k>T_{\mathrm{w}}$}
        \State Sample distinct domains $s,t\in\mathcal{E}$ and a label derangement $\pi$
        \State $\bar w\gets\operatorname{sg}(w)$
        \State $\mathcal{L}^{\mathrm{cw}}_s\gets\operatorname{CE}_{B_s}(\bar w,\theta;\pi)$, $\quad \mathcal{L}^{\mathrm{cw}}_t\gets\operatorname{CE}_{B_t}(\bar w,\theta;\pi)$
        \State $g_s\gets\nabla_{\bar w}\mathcal{L}^{\mathrm{cw}}_s$, $\quad g_t\gets\nabla_{\bar w}\mathcal{L}^{\mathrm{cw}}_t$ \Comment{retain graph}
        \State $\displaystyle \mathcal{L}\gets\mathcal{L}+\lambda\left(1-\frac{g_s^\top g_t}{\|g_s\|_2\|g_t\|_2}\right)$
    \EndIf
    \State $(\theta,w)\gets\operatorname{OuterOptStep}\!\left((\theta,w),\nabla_{\theta,w}\mathcal{L}\right)$
\EndFor
\end{algorithmic}
\end{algorithm}

Computing $g_s$ and $g_t$ with graph retention allows the cosine penalty to propagate higher-order gradients through $f_\theta$. The detached copy $\bar w$ keeps this auxiliary gradient path separate from the deployed classifier, whose direct training signal comes from $\mathcal{L}_{\mathrm{ERM}}$. A one-step virtual classifier, $w'=w-\alpha g_s$, is formed separately for transfer diagnostics and model selection. Losses evaluated at $w'$ are reserved for these evaluations and do not enter the training objective. The resulting procedure combines ordinary ERM updates with cross-domain alignment of counter-world gradients.

\subsection{Optimization and Search Space}

\begin{table}[htbp]
\centering
\caption{Scratch OOWDAlign training and checkpoint protocol.}
\label{tab:oowdalign_protocol}
\begin{tabular}{lcc}
\toprule
Setting & ResNet-18 & ResNet-50 \\
\midrule
Training steps & 5,000 & 10,000 \\
Batch size per domain & 32 & 32 \\
Learning rate & $5\times10^{-5}$ & $5\times10^{-5}$ \\
Weight decay & 0 & 0 \\
Selection virtual steps & 1 & 1 \\
Selection step size $\alpha$ & $10^{-3}$ & $10^{-3}$ \\
\bottomrule
\end{tabular}
\end{table}

Table~\ref{tab:oowdalign_protocol} summarizes the optimization settings shared across runs. We sweep $\lambda\in\{0.03,0.1,0.3\}$ and warmup steps in $\{0,1000,2000\}$, producing nine OOWDAlign runs for each trial and held-out domain. Experiments use three trial seeds. For each backbone, ERM and OOWDAlign share the same base optimizer settings and training horizon. The resulting checkpoint pool is passed to the source-only selection procedure described next.

\subsection{Source-Only Transfer-Based Model Selection}

The selection procedure extends the same transfer principle to checkpoint ranking while using only visible-domain data. For a candidate checkpoint \(c\), we form a virtual classifier update \(w'=w-\alpha g_s\) on one visible domain and measure the relative counter-world loss reduction on another visible domain:
\begin{equation}
r_{s\rightarrow t}(c)=
\frac{\mathcal{L}_t(w)-\mathcal{L}_t(w')}
{\max(\mathcal{L}_t(w),\epsilon)} .
\label{eq:transfer_selection}
\end{equation}
DomainBed IID selection ranks hyperparameter runs and checkpoints by mean accuracy on the out splits of the three visible training domains. Our transfer-based rule augments this source-IID signal with a fixed counter-world transfer evaluation on the same splits. This evaluation disables augmentation and uses four batches of 16 examples per domain, four fixed derangements, and $\alpha=10^{-3}$. For each checkpoint, we enumerate all six directed pairs among the three visible domains and average Eq.~\ref{eq:transfer_selection}.

Selection proceeds in two stages. We first retain the three checkpoints with the highest source-IID accuracy from each hyperparameter run. Letting $v(c)$ denote the source-IID accuracy of candidate $c$, we then form
\begin{equation}
\mathcal{C}_{1\mathrm{pp}}=\{c:v(c)\geq\max_{c'}v(c')-0.01\},\qquad
c^*=\arg\max_{c\in\mathcal{C}_{1\mathrm{pp}}}\mathbb{E}[r_{s\rightarrow t}(c)].
\end{equation}
This rule fixes all $12$ choices (four held-out domains times three trials) from source-only metrics before held-out accuracies are attached for reporting. As in standard DomainBed model selection, each held-out domain may yield a different checkpoint because it induces a different set of visible training domains.

\subsection{Full Results and DomainBed Baselines}
\label{app:oowdalign_results}

We compare OOWDAlign against ERM and four representative DG methods that cover complementary approaches to cross-domain generalization. ERM serves as an important reference point: the DomainBed study showed that carefully tuned ERM is itself a strong DG baseline and that many specialized methods do not consistently outperform it~\citep{gulrajani2021domainbed}. Beyond ERM, CORAL aligns second-order feature statistics across domains~\citep{sun2016deep}; Mixup regularizes learning through interpolation between examples and labels~\citep{yan2020improve}; Fish promotes cross-domain gradient agreement through gradient matching~\citep{shi2022gradient}; and GGA is a recent optimization-based method that uses gradient-guided annealing to steer training toward solutions with better cross-domain generalization~\citep{ballas2025gradient}. Together, these baselines span feature alignment, interpolation-based regularization, gradient matching, and gradient-aware optimization.

All methods are evaluated with randomly initialized ResNet-18 and ResNet-50 backbones under the same DomainBed leave-one-domain-out protocol. For ERM, CORAL, Mixup, and Fish, we use the official implementations provided by DomainBed~\citep{gulrajani2021domainbed}. For GGA, which was originally evaluated with pretrained models, we adapt the implementation from the original work~\citep{ballas2025gradient} to our scratch-training setting while retaining its gradient-guided annealing procedure. Table~\ref{tab:oowdalign_main} summarizes the aggregate results, and Table~\ref{tab:oowdalign_domains} reports the corresponding per-domain results.

Across the four dataset--backbone configurations, ERM remains highly competitive, outperforming all compared DG baselines on average. OOWDAlign improves the equal-weight average over ERM from \(40.21\%\) to \(40.59\%\), and OOWD-based transfer selection further raises it to \(41.63\%\). The full method achieves the best overall average and the best performance on both PACS backbones, while remaining competitive on OfficeHome. These results suggest that counter-world transfer provides a useful generalization signal even in a setting where standard ERM is already difficult to improve upon.

\begin{table}[htbp]
\centering
\caption{Held-out-domain accuracy (\%) for scratch models under DomainBed~\citep{gulrajani2021domainbed} leave-one-domain-out evaluation. Values are means over three trials.}
\label{tab:oowdalign_main}
\small
\setlength{\tabcolsep}{5pt}
\begin{tabular}{@{}lccccc@{}}
\toprule
& \multicolumn{2}{c}{PACS}
& \multicolumn{2}{c}{OfficeHome}
& \multirow{2}{*}{Avg.} \\
\cmidrule(lr){2-3}\cmidrule(lr){4-5}
Method
& R18 & R50
& R18 & R50
& \\
\midrule
ERM
& 50.12 & \underline{51.36}
& 29.41 & 29.97
& 40.21 \\

CORAL
& 50.93 & 46.49
& \textbf{30.23} & 30.44
& 39.52 \\

Mixup
& 50.22 & 47.07
& 29.07 & \textbf{31.09}
& 39.36 \\

Fish
& 50.25 & 47.11
& 28.69 & 29.58
& 38.91 \\

GGA
& 49.00 & 49.15
& \underline{29.83} & 29.86
& 39.46 \\

\rowcolor{gray!10}
OOWDAlign
& \underline{51.74} & 50.31
& 29.80 & 30.54
& \underline{40.59} \\

\rowcolor{gray!10}
 + transfer selection
& \textbf{53.42} & \textbf{52.34}
& 29.70 & \underline{31.04}
& \textbf{41.63} \\
\bottomrule
\end{tabular}
\end{table}

\begin{table}[htbp]
\centering
\caption{Per-domain scratch DG accuracy (\%), averaged over three trials. Transfer denotes transfer-based model selection. CORAL, Mixup, and Fish use the default DomainBed implementations.}
\label{tab:oowdalign_domains}
\resizebox{\textwidth}{!}{%
\begin{tabular}{lllrrrrr}
\toprule
Dataset & Backbone & Method & Art & Cartoon/Clipart & Photo/Real-World & Sketch/Product & Average \\
\midrule
\multirow{14}{*}{PACS} & \multirow{7}{*}{ResNet-18} & ERM + IID & 37.36 & 56.54 & 65.02 & 41.56 & 50.12 \\
& & CORAL & 40.61 & 54.32 & 55.41 & 53.36 & 50.93 \\
& & Mixup & 42.57 & 51.17 & 56.64 & 50.49 & 50.22 \\
& & Fish & 40.27 & 55.51 & 52.62 & 52.59 & 50.25 \\
& & GGA & 37.56 & 52.45 & 63.17 & 42.81 & 49.00 \\
& & OOWDAlign + IID & 42.26 & 54.66 & 66.47 & 43.58 & 51.74 \\
& & OOWDAlign + transfer & 41.85 & 55.65 & 67.07 & 49.10 & 53.42 \\
\cmidrule(lr){2-8}
& \multirow{7}{*}{ResNet-50} & ERM + IID & 37.97 & 54.12 & 62.50 & 50.85 & 51.36 \\
& & CORAL & 37.67 & 48.51 & 52.84 & 46.96 & 46.49 \\
& & Mixup & 39.52 & 49.43 & 58.31 & 41.04 & 47.07 \\
& & Fish & 39.58 & 49.16 & 53.79 & 45.92 & 47.11 \\
& & GGA & 37.67 & 53.61 & 62.67 & 42.65 & 49.15 \\
& & OOWDAlign + IID & 40.13 & 51.51 & 65.67 & 43.92 & 50.31 \\
& & OOWDAlign + transfer & 40.15 & 53.02 & 65.27 & 50.92 & 52.34 \\
\midrule
\multirow{14}{*}{OfficeHome} & \multirow{7}{*}{ResNet-18} & ERM + IID & 20.44 & 22.21 & 36.45 & 38.53 & 29.41 \\
& & CORAL & 20.19 & 23.25 & 39.84 & 37.64 & 30.23 \\
& & Mixup & 20.20 & 22.09 & 37.51 & 36.46 & 29.07 \\
& & Fish & 19.48 & 22.46 & 37.76 & 35.04 & 28.69 \\
& & GGA & 20.29 & 22.64 & 39.24 & 37.16 & 29.83 \\
& & OOWDAlign + IID & 20.67 & 22.68 & 36.92 & 38.92 & 29.80 \\
& & OOWDAlign + transfer & 19.96 & 23.33 & 36.74 & 38.79 & 29.70 \\
\cmidrule(lr){2-8}
& \multirow{7}{*}{ResNet-50} & ERM + IID & 20.24 & 24.34 & 35.65 & 39.64 & 29.97 \\
& & CORAL & 20.99 & 25.76 & 40.28 & 34.73 & 30.44 \\
& & Mixup & 21.52 & 25.76 & 40.64 & 36.41 & 31.09 \\
& & Fish & 20.39 & 24.98 & 38.81 & 34.14 & 29.58 \\
& & GGA & 19.14 & 24.77 & 39.95 & 35.57 & 29.86 \\
& & OOWDAlign + IID & 20.10 & 25.16 & 37.22 & 39.67 & 30.54 \\
& & OOWDAlign + transfer & 20.79 & 26.08 & 37.99 & 39.31 & 31.04 \\
\bottomrule
\end{tabular}}
\end{table}

\subsection{Selector Control and Scope}

To examine whether the selector provides a general checkpoint-ranking advantage, we apply the same source-only rule to ERM checkpoints and report the results in Table~\ref{tab:oowdalign_erm_control}. Across the ERM runs, transfer-based selection changes the equal-weight average by $-0.15$ points. Applied to OOWDAlign checkpoints, the same selector adds $1.03$ points over IID selection. This pattern suggests that the transfer score is most informative within the checkpoint pool shaped by the OOWDAlign objective.

\begin{table}[htbp]
\centering
\caption{Applying the same source-only selector to ERM checkpoints. Accuracy is mean $\pm$ standard deviation over three trials.}
\label{tab:oowdalign_erm_control}
\begin{tabular}{llrrr}
\toprule
Dataset & Backbone & ERM + IID & ERM + transfer selection & Difference \\
\midrule
PACS & ResNet-18 & $50.12\pm1.35$ & $50.26\pm1.15$ & $+0.14$ \\
PACS & ResNet-50 & $51.36\pm0.82$ & $50.91\pm0.77$ & $-0.45$ \\
OfficeHome & ResNet-18 & $29.41\pm0.36$ & $29.43\pm0.37$ & $+0.02$ \\
OfficeHome & ResNet-50 & $29.97\pm0.31$ & $29.67\pm0.56$ & $-0.30$ \\
\midrule
\multicolumn{2}{l}{Equal average} & $40.21$ & $40.07$ & $-0.15$ \\
\bottomrule
\end{tabular}
\end{table}

\end{document}